\documentclass{article} %
\usepackage{iclr2027_conference,times}

\usepackage{amsmath,amsfonts,bm}

\def\eqref#1{equation~\ref{#1}}

\def\1{\bm{1}}

\DeclareMathAlphabet{\mathsfit}{\encodingdefault}{\sfdefault}{m}{sl}
\SetMathAlphabet{\mathsfit}{bold}{\encodingdefault}{\sfdefault}{bx}{n}

\usepackage{caption}
\usepackage{hyperref}
\usepackage[capitalize]{cleveref}
\usepackage{url}
\usepackage{graphicx}
\usepackage{booktabs}
\usepackage{multirow}
\usepackage{wrapfig}
\usepackage{amssymb} %
\usepackage{xspace}
\usepackage{enumitem}
\usepackage[table]{xcolor}
\definecolor{first}{HTML}{FFB5C2}
\definecolor{second}{HTML}{B0DFF4}
\newcommand{\rev}[1]{#1}

\newcommand{\ours}{GG4D\xspace}

\title{\ours: Geometry-Guided Dynamic Novel-View Synthesis}

\author{Daeyeon Kim$^{1}$ \quad Jinhyeok Kim$^{1}$ \quad Jungeon Kim$^{2}$ \quad Kyuwon Kim$^{2}$ \quad Sunghyun Cho$^{1}$ \\[6pt]
$^{1}$POSTECH \quad $^{2}$Samsung Electronics}

\iclrfinalcopy
\begin{document}

\maketitle

\begin{abstract}
Dynamic novel-view synthesis lets us freely explore a captured moving scene from any viewpoint, enabling free-viewpoint video and immersive VR and AR.
To this end, feedforward methods synthesize novel views in a single forward pass without per-scene optimization. 
Among them, one line predicts explicit 3D representations such as 3D Gaussians, while another directly predicts target views from input images using a learned implicit renderer.
Yet explicit methods are limited in fidelity by geometry errors and their fixed rendering process, and implicit renderers without shared 3D geometry struggle to maintain multi-view consistency.
In this paper, we present \textbf{\ours}, a feedforward framework for dynamic novel-view synthesis that combines explicit scene geometry with implicit image synthesis to achieve both multi-view consistency and high rendering fidelity.
First, to aggregate geometry across frames without mixing dynamic regions from different timesteps, we propose an efficient segmentation module that separates static and dynamic regions without off-the-shelf optical flow or segmentation models.
Using this separation, we construct a 4D point cloud for explicit 3D representation that guides novel-view synthesis.
Second, to enable high-fidelity rendering in real time, we propose Large Chunk Attentive Test-Time Training (LaCAT), which effectively encodes input observations into a compact scene memory through attention.
Our implicit renderer, built upon it, summarizes the input video once and reuses this information to synthesize high-quality novel views in real time.
Extensive experiments demonstrate that \ours achieves state-of-the-art quality and multi-view consistency on both monocular and multi-view dynamic scene benchmarks, taking a step toward immersive applications.
Please see our website for more results: \url{https://daeyeonkr.github.io/publication/GG4D/}
\end{abstract}

\begingroup
\setstretch{0.97}
\section{Introduction}
\label{sec:intro_new}

Novel-view synthesis (NVS) of dynamic scenes takes monocular or multi-view videos of a time-varying scene and synthesizes photorealistic images from novel viewpoints.
This technique enables a wide range of applications, such as free-viewpoint video, virtual and augmented reality, and interactive content creation.
To this end, optimization-based approaches~\citep{park2021nerfies,park2021hypernerf,yang2023deformable3dgs,wu20244dgs,lei2025mosca} extend NeRF~\citep{mildenhall2020nerf} or 3DGS~\citep{kerbl20233dgs} to dynamic scenes and achieve photorealistic results by fitting the representation to each scene.
While promising, these methods typically rely on time-consuming iterative optimization, reducing their practical applicability.

To avoid this lengthy per-scene optimization, feedforward approaches have emerged that synthesize novel views of dynamic scenes in a single forward pass.
One line of work predicts time-varying 3D Gaussian primitives~\citep{xu20254dgt,2026movies,lin2025dgslrm,liang2025btimer,wu2026streamsplat}.
Since novel views are rendered from an explicit 3D representation, these methods naturally preserve strong multi-view consistency.
Yet, errors in the predicted geometry and a fixed rendering pipeline can constrain rendering fidelity~\citep{jin2025lvsm}.
Another line of work, including FSM~\citep{ma2026fsm} and REON~\citep{kim2026reonnvs}, follows LVSM~\citep{jin2025lvsm} and uses a learned implicit renderer to directly synthesize target images without an explicit 3D representation.
Learning the rendering function from data provides considerable flexibility and can yield higher rendering fidelity.
While effective, without shared 3D geometry to anchor their predictions, these methods struggle to maintain multi-view consistency under diverse camera transformations.

In static novel-view synthesis, PVSM~\citep{wu2026pvsm} introduces explicit 3D geometry into an implicit rendering pipeline to improve multi-view consistency.
Using geometry estimated by a geometric foundation model~\citep{keetha2026mapanything}, it unprojects the input images into a shared coordinate system to construct a single 3D point cloud.
For each target view, an implicit renderer processes the point-cloud projection together with the input images to synthesize the final image.
However, extending this design to dynamic scenes presents two challenges.
First, merging observations from different timesteps into a single point cloud mixes different positions of moving objects, causing ghosting in the projection.
Second, processing all input images for every output frame incurs repeated computation whose cost grows with the number of input images, hindering its application to videos with many frames.

In this paper, we propose \textbf{\ours}, a feedforward NVS framework for dynamic scenes that combines the multi-view consistency of explicit 3D representations with the high rendering fidelity of implicit image synthesis.
Unlike Gaussian-based methods, \ours synthesizes each target image with a learned implicit renderer, while anchoring the synthesis in explicit scene geometry.
Whereas PVSM is limited to static 3D scenes, \ours constructs a 4D point cloud from monocular or multi-view video, extending geometry-guided implicit rendering to dynamic scenes.

Constructing this 4D point cloud requires separating static and dynamic regions, so that static geometry can be accumulated across frames while dynamic geometry is kept separate for each timestep.
Existing motion segmentation approaches typically rely on external models or additional cross-view analysis~\citep{huang2025seganymo,he2026geomotion,hu2026vggt4d}, introducing extra computation while still producing inaccurate or incomplete masks.
We therefore propose an efficient and accurate segmentation method that reuses features already computed by the geometric foundation model~\citep{wang2026vggtomega} during geometry estimation.
Yet, directly classifying individual patches using these features often identifies only parts of a moving object.
We instead group patches into semantically coherent regions and predict a static or dynamic label for each region, enabling accurate and stable coverage of moving objects without additional off-the-shelf optical flow or segmentation models.

We use the projection of this 4D point cloud to guide implicit image synthesis.
However, the projection can contain holes and distortions, so the renderer also uses appearance information from the input frames to synthesize high-quality images.
To avoid processing all input frames for every output frame, we build on Large Chunk Test-Time Training (LaCT)~\citep{zhang2026lact}, which stores input information in a reusable scene memory.
Yet, LaCT builds this memory with limited direct interaction between input views, making it harder to combine information about the scene from different viewpoints.
To address this, we introduce Large Chunk Attentive Test-Time Training (LaCAT), which allows input views to exchange information directly through cross-view attention while building the scene memory.
This improves synthesis quality without increasing the per-frame neural rendering cost, since the additional computation occurs only when the scene memory is built.

The resulting scene memory and the 4D point cloud together allow our framework to separate \textit{scene~construction} from \textit{target-view rendering}.
The construction stage prepares both representations from the input video, while the rendering stage reuses them to synthesize each output frame in real time.
Users can therefore change viewpoints interactively during video playback without repeating scene construction, sharing the preparation cost across different viewing trajectories.

Extensive experiments demonstrate that \ours achieves state-of-the-art visual quality and multi-view consistency under monocular and multi-view settings, improving over the best feedforward baseline by 3.8 dB mPSNR on DyCheck~\citep{dycheck} and 3.3 dB PSNR on Neural3D~\citep{li2022neural3dvideo}.
After scene construction, \ours renders at 58 FPS at $512$ resolution, supporting interactive free-viewpoint video rendering.
We summarize our contributions as follows:
\begin{itemize}[leftmargin=*]
\setlength\itemsep{0.1em}
\item We introduce \ours, a feedforward NVS framework for dynamic scenes that combines the multi-view consistency of explicit 3D geometry with the rendering fidelity of implicit image synthesis.
\item \rev{We propose an efficient and accurate dynamic region segmentation method that learns to classify semantic regions as dynamic from the features of a frozen geometric foundation model, without relying on off-the-shelf optical flow or segmentation models.}
\item \rev{We present Large Chunk Attentive Test-Time Training, which builds the scene memory with a query-addressed, attention-augmented regression target to capture cross-view relationships among input views, improving rendering quality without increasing per-view neural rendering cost.}
\item \ours achieves state-of-the-art quality on monocular and multi-view dynamic scene benchmarks and supports interactive free-viewpoint video through real-time rendering after scene construction.
\end{itemize}

\par
\endgroup

\begingroup
\setstretch{0.97}
\section{Related Work}
\label{sec:related}

\paragraph{Feedforward NVS for Static Scenes.}
\label{sec:rw_static}
Feedforward NVS methods synthesize novel views from sparse input in a single forward pass, avoiding costly per-scene optimization.
Early approaches in this direction regress pixel-aligned 3D Gaussians and render them by rasterization~\citep{charatan2024pixelsplat, chen2024mvsplat, xu2024depthsplat, zhang2024gslrm, ye2025noposplat}.
\rev{More recently, tttLRM~\citep{wang2026tttlrm} scales this line to long input sequences by compressing the input views into fast weights with test-time training layers and decoding them into 3D Gaussians.}
While effective, LVSM~\citep{jin2025lvsm} pointed out that the inductive bias of a predefined 3D representation and rendering equation limits expressiveness, and showed that rendering target images implicitly with a learned renderer achieves higher quality.
Motivated by this, subsequent methods have followed this implicit rendering~\citep{jiang2025rayzer, wang2026less3depend, kim2026svsm}. 
Without shared 3D geometry, these models are left to infer scene structure implicitly, and their consistency tends to degrade under large viewpoint changes. To bring geometry back into this pipeline, PVSM~\citep{wu2026pvsm} unprojects all input images into a single point cloud with a geometric foundation model~\citep{keetha2026mapanything} and conditions the learned renderer on its projection onto the target view, which improves fidelity, cross-view consistency, and robustness to diverse camera transformations. 
Yet because PVSM treats the input images as an unordered set without distinguishing static geometry from time-varying dynamic geometry, it remains limited to static scenes. 
Moreover, its renderer re-processes every input image for each target view, so rendering latency grows with the number of input views.
In contrast, our framework separates static and dynamic geometry into a temporally structured 4D point cloud to extend feedforward, geometry-conditioned rendering to dynamic scenes.
Furthermore, instead of re-processing every input image for each target view, it encodes input-view observations into a scene memory, so that rendering a new target view requires only this memory, keeping latency nearly constant in the number of input views.
\vspace{-2ex}

\paragraph{NVS for Dynamic Scenes.}
\label{sec:rw_dynamic}
Unlike static scenes, dynamic scenes require NVS methods to account for geometry that changes over time.
Optimization-based methods extend static 3D representations over time by modeling motion with deformation fields or explicit motion trajectories~\citep{wu20244dgs, wang2025shapeofmotion, lei2025mosca, yan2025igs}. 
Feedforward methods have also evolved from reconstructing static scenes to capturing scene dynamics, without requiring per-scene optimization.
One line of work predicts 3D Gaussian primitives together with their temporal deformation~\citep{xu20254dgt, 2026movies, lin2025dgslrm, liang2025btimer, quesado2026livestre4m}.
Another line extends implicit image synthesis to dynamic scenes~\citep{ma2026fsm, kim2026reonnvs}, yielding higher rendering fidelity but struggling to remain multi-view consistent under diverse camera transformations.
Among these, FSM~\citep{ma2026fsm} adopts a test-time training renderer~\citep{zhang2026lact} that stores the input observations into a scene memory, keeping the rendering cost constant regardless of the number of input views. 
Yet, when constructing this memory, FSM combines observations across input views only indirectly through the memory, which can limit rendering fidelity.
In contrast, our framework enables direct cross-view interaction during scene memory construction, improving rendering quality without increasing per-view rendering cost.
Moreover, we leverage explicit 3D representations while synthesizing novel views implicitly to achieve both multi-view consistency and high rendering fidelity.
\vspace{-2ex}

\paragraph{\rev{Dynamic Region Segmentation.}}
\label{sec:rw_segmentation}
\rev{Reconstructing dynamic scenes requires separating dynamic regions from static ones.
D$^2$NeRF~\citep{wu2022d2nerf} decouples a monocular video into static and dynamic radiance fields through self-supervised per-scene optimization, which takes hours for each scene.
SegAnyMo~\citep{huang2025seganymo} avoids per-scene optimization and instead relies on several off-the-shelf models for tracking, depth, and segmentation, which makes it slow.
More recent methods read motion cues from geometric foundation models.
Easi3R~\citep{chen2025easi3r} computes dynamic scores from the cross-attention statistics of DUSt3R~\citep{wang2024dust3r}, aggregates them over clusters of encoder features, and thresholds the result.
VGGT4D~\citep{hu2026vggt4d} extends these attention cues to the global attention of VGGT~\citep{wang2025vggt}.
Both decide dynamic regions with handcrafted rules on attention statistics.
DAS3R~\citep{xu2024das3r} instead trains a per-pixel mask head on frozen features of a pairwise geometric foundation model, and GeoMotion~\citep{he2026geomotion} trains a per-pixel decoder on frozen $\pi^3$~\citep{wang2026pi3} features together with optical flow.
In contrast, our method forms semantic regions from the features of a frozen geometric foundation model and learns to classify each region as dynamic.
Unlike Easi3R and VGGT4D, it decides dynamic regions with a learned readout rather than handcrafted rules, and unlike DAS3R and GeoMotion, it makes this decision for each region rather than for each pixel, without relying on off-the-shelf optical flow or segmentation models.}

\par
\endgroup

\section{\ours}
\label{sec:method}

\begin{figure*}[t]
\centering
    \includegraphics[width=\textwidth]{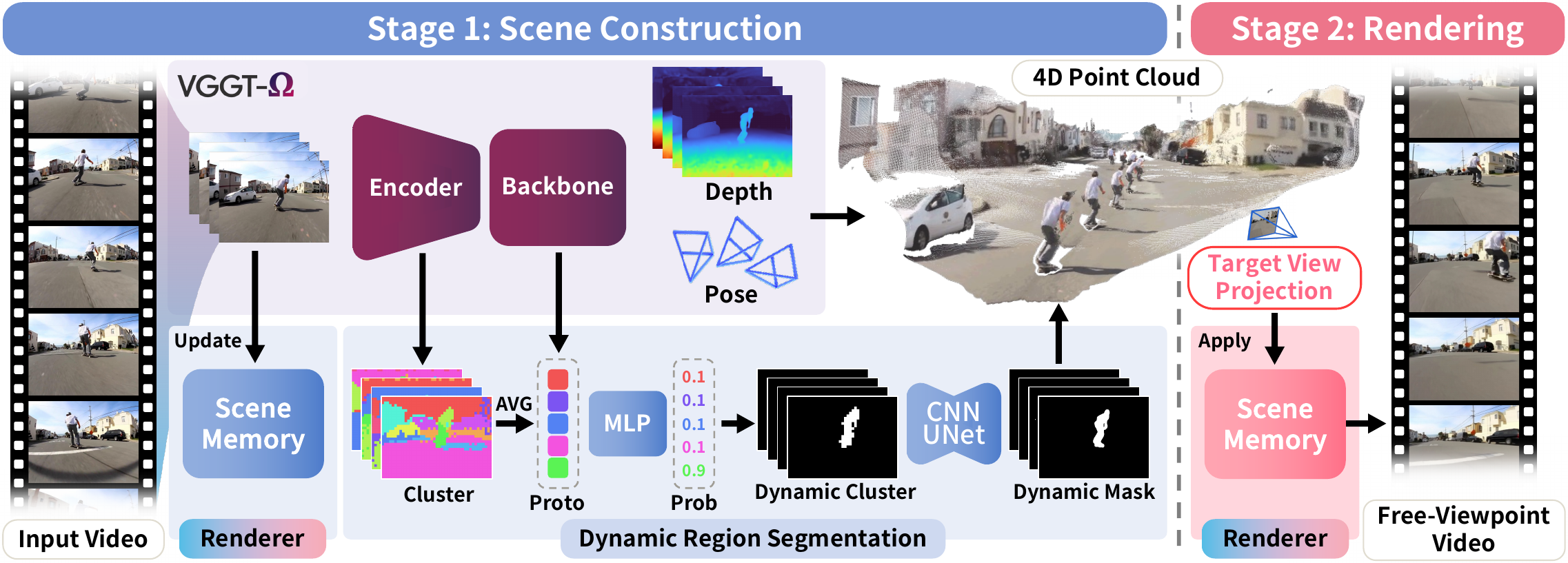}
    \vspace{-3ex}
    \caption{
    \textbf{Overview of \ours.} 
    Given an input video, \ours operates in two stages.
    \textbf{Stage 1: Scene Construction.} A frozen VGGT-$\Omega$~\citep{wang2026vggtomega} estimates depth and pose, and its internal features are clustered and classified to separate dynamic regions, yielding a 4D point cloud. The input frames are also encoded into a scene memory.
    \textbf{Stage 2: Rendering.} For each target view, the point cloud is projected into the target view, and the renderer synthesizes the novel view from this projection by reading the stored scene memory.
    }
    \label{fig:overview}
    \vspace{-1ex}
\end{figure*}

\cref{fig:overview} provides an overview of our framework.
Given video frames $\{\mathbf{I}^{k}_{t}\}$ capturing a dynamic scene, our goal is to synthesize an image $\hat{\mathbf{I}}^{\mathrm{tgt}}$ at a target camera $\mathbf{P}^{\mathrm{tgt}}$ and timestep $t^{\mathrm{tgt}}$ in a feedforward manner.
The superscript $k = 1, \ldots, K$ indexes input views, the subscript $t = 1, \ldots, T$ indexes timesteps, and monocular video corresponds to $K{=}1$.
During scene construction, we build a 4D point cloud by separating static and dynamic geometry (\cref{sec:method_masking}) and construct a scene memory from the input frames (\cref{sec:method_memory}).
During rendering, we project the point cloud at the requested timestep onto the target camera and synthesize the output image using this projection and the scene memory (\cref{sec:method_renderer}).

\subsection{4D Point Cloud Construction}
\label{sec:method_masking}

To construct a 4D point cloud from input frames $\{\mathbf{I}^{k}_{t}\}$, we use the corresponding depth maps $\{\mathbf{D}^{k}_{t}\}$ and camera parameters $\{\mathbf{P}^{k}_{t}\}$, both readily obtained from a geometric foundation model, VGGT-$\Omega$~\citep{wang2026vggtomega}.\looseness=-1

\paragraph{Dynamic Region Segmentation.}
\citet{wang2026vggtomega} observed that moving regions can be separated from static surroundings in the intermediate image features of VGGT-$\Omega$, even without explicit motion supervision.
Building on this finding, we reuse features from the global attention layers already used during geometry estimation.
These layers incorporate cross-frame information into patch-level image tokens, forming a feature map $\mathbf{G}^{k}_{t}$ for each image $\mathbf{I}^{k}_{t}$.
A natural approach is to train a lightweight binary classifier on these tokens to label each patch as static or dynamic.
Unfortunately, this naive approach often misses parts of a moving object, so that the missed geometry is incorrectly accumulated into the static point cloud.
To improve object coverage, we group tokens into semantically coherent regions and assign a shared static--dynamic label to each region, allowing patches with ambiguous motion cues to benefit from evidence elsewhere in the region.\looseness=-1

To form semantically coherent regions, we use the semantic features of VGGT-$\Omega$'s image encoder, which is fine-tuned from DINOv3~\citep{simeoni2025dinov3}.
We apply agglomerative clustering~\citep{mullner2011agglomerative} to the encoder features of each image independently, partitioning its patch positions into clusters $\{\mathcal{C}_i\}$.
The number of clusters is not predetermined, and a single merge threshold controls the granularity of the regions.\looseness=-1

After clustering, we determine whether each cluster is dynamic in two steps.
We first compute a prototype $\bar{\mathbf{g}}_i$ for each cluster $\mathcal{C}_i$ by averaging its global-attention features in $\mathbf{G}^{k}_{t}$.
We then feed $\bar{\mathbf{g}}_i$ into a small MLP that predicts a dynamic probability $\rho_i$:
\begin{equation}
\bar{\mathbf{g}}_i
=
\frac{1}{|\mathcal{C}_i|}
\sum_{p \in \mathcal{C}_i} \mathbf{G}^{k}_{t}[p],
\qquad
\rho_i = \mathrm{MLP}\bigl(\bar{\mathbf{g}}_i\bigr),
\label{eq:cluster_prob}
\end{equation}
where $\mathbf{G}^{k}_{t}[p]$ denotes the feature vector at patch position $p$.
The union of all clusters satisfying $\rho_i > \tau$ forms a coarse dynamic mask $\tilde{\mathbf{M}}^{k}_{t}$ at patch resolution.
Finally, a U-Net~\citep{ronneberger2015unet} refines this mask into a pixel-level mask $\mathbf{M}^{k}_{t}$ using the input image and estimated depth:
\begin{equation}
\mathbf{M}^{k}_{t}
=
\mathrm{UNet}\bigl(
[\mathbf{I}^{k}_{t},\,
\tilde{\mathbf{M}}^{k}_{t},\,
\mathbf{D}^{k}_{t}]
\bigr),
\label{eq:unet_refine}
\end{equation}
where $[\cdot]$ denotes channel-wise concatenation.
\vspace{-1ex}

\paragraph{Static-Dynamic Accumulation.}
Given the depth maps $\{\mathbf{D}^{k}_{t}\}$, camera parameters $\{\mathbf{P}^{k}_{t}\}$, and dynamic masks $\{\mathbf{M}^{k}_{t}\}$, we unproject each pixel into a shared world coordinate system.
Points from static pixels are accumulated across all views and timesteps into a static point cloud $\mathbb{C}^{\mathrm{s}}$.
Points from dynamic pixels are collected across views separately for each timestep into $\mathbb{C}^{\mathrm{d}}_{t}$.
The point cloud at timestep $t$ is then
\begin{equation}
\mathbb{C}_{t}
=
\mathbb{C}^{\mathrm{s}} \cup \mathbb{C}^{\mathrm{d}}_{t}.
\end{equation}
Each point stores its observed color, the viewing direction from which it was captured, and a static--dynamic label, which together serve as conditioning information during target-view rendering.

\subsection{Scene Memory Construction with LaCAT}
\label{sec:method_memory}

We construct a scene memory from the input images and their corresponding camera rays to provide appearance information for target-view rendering.
We first review the memory mechanism of LaCT, then describe LaCAT and its use in constructing the scene memory.

\paragraph{Preliminaries: TTT and LaCT.}
Test-time training (TTT)~\citep{sun2025learning} provides a memory-based alternative to attention layers in Transformers.
Standard attention retrieves information for each query by computing a weighted combination of the input values using their corresponding keys.
This requires accessing the input keys and values for every query.
TTT instead learns key--value associations in the weights $W$ of a small neural network $f_W$, allowing subsequent queries to retrieve information by evaluating this network.
These weights, referred to as \textit{fast weights}~\citep{schlag2021linear}, store input information through an \textit{update} operation and retrieve it through an \textit{apply} operation.
Recently, Large Chunk Test-Time Training (LaCT)~\citep{zhang2026lact} has scaled this update to chunks of up to millions of tokens, achieving strong results across diverse tasks such as novel-view synthesis, language modeling, and autoregressive video generation.

Specifically, each input token $x_j$ is projected into a key $k_j$, a value $v_j$, and a query $q_j$.
The update trains the memory network to predict each token's value from its key:
\begin{equation}
f_W(k_j) \approx v_j.
\label{eq_lact_update}
\end{equation}
LaCT learns these associations jointly over a large chunk of input tokens by adjusting $W$ to minimize the prediction loss.
The apply then retrieves information from the updated memory using $q_j$:
\begin{equation}
o_j = f_W(q_j).
\label{eq_lact_apply}
\end{equation}

The quality of this readout depends on how effectively input information is stored in the memory.
In LaCT, each TTT layer is preceded by window attention and followed by a feedforward layer, together forming a LaCT block.
Although window attention allows direct information exchange within each local window, the subsequent TTT update trains the memory to store information from each token without any objective for capturing relationships between tokens.
Consequently, the memory may not fully capture relationships across input, limiting synthesis quality.

\paragraph{Large Chunk Attentive Test-Time Training.}

To build a memory that explicitly captures relationships between tokens, we propose Large Chunk Attentive Test-Time Training (LaCAT).
For each token, LaCAT uses attention to gather information from all input tokens.
We incorporate this information into the memory by adding the attention response $a_j$ to the token's own value $v_j$ and training the memory network to predict the combined target:
\begin{equation}
f_W(q_j) \approx v_j + \gamma a_j,
\qquad
a_j = \mathrm{Attn}\bigl(q_j,\,K,\,V\bigr),
\label{eq:lacat_update}
\end{equation}
where $K$ and $V$ contain the keys and values of all input tokens, and $\gamma$ is a learnable scalar controlling the contribution of the attention response.
We use $q_j$ instead of $k_j$ as the input to $f_W$ so that it matches the query used to compute $a_j$.
The target retains the token's own information through $v_j$, alongside the information gathered from other tokens through $a_j$.
Our ablation shows that this combined target yields better rendering quality than using the attention response alone.
Each LaCAT block retains the window-attention and feedforward layers of LaCT, but fits its memory network to the targets defined in \cref{eq:lacat_update}.
The fast-weight memory size and the apply operation of \cref{eq_lact_apply} remain unchanged.

\paragraph{Scene Memory Construction from Input Frames.}
Our renderer stacks LaCAT blocks, each with its own fast weights.
For each input image $\mathbf{I}^{k}_{t}$, we concatenate the image with its pixel-wise Pl\"ucker ray map computed from $\mathbf{P}^{k}_{t}$.
We divide the result into patches and map them to tokens using a learned linear projection.
Tokens from all input frames pass through the stacked LaCAT blocks, fitting each block's fast weights to the targets defined in \cref{eq:lacat_update}.
The resulting fast weights collectively form the scene memory used during target-view rendering.

\subsection{Geometry-Guided Target-View Rendering}
\label{sec:method_renderer}

\paragraph{Target-View Conditioning.}
To provide the renderer with explicit geometric guidance for the target view, we take the 4D point cloud $\mathbb{C}_{t}$ at the target timestep, denoted $\mathbb{C}_{\mathrm{tgt}}$, and project it onto the target camera $\mathbf{P}^{\mathrm{tgt}}$.
Rasterization produces a conditioning map $\mathbf{A}$ aligned with the target view and at the same spatial resolution as the output image:
\begin{equation}
\mathbf{A}
=
\bigl[
\mathbf{A}_{c},\,
\mathbf{A}_{\omega},\,
\mathbf{A}_{d},\,
\mathbf{A}_{m}
\bigr]
=
\mathtt{Rast}\bigl(
\mathbb{C}_{\mathrm{tgt}},\,
\mathbf{P}^{\mathrm{tgt}}
\bigr),
\label{eq:rast}
\end{equation}
where $\mathbf{A}_{c}$ stores the observed color of the point visible at each pixel, $\mathbf{A}_{\omega}$ stores its observation direction rotated into the target camera frame, $\mathbf{A}_{d}$ stores its depth in the target view, and $\mathbf{A}_{m}$ indicates whether it is static or dynamic.
\vspace{-1ex}

\paragraph{Image Synthesis.}
We concatenate $\mathbf{A}$ with the target Pl\"ucker ray map computed from $\mathbf{P}^{\mathrm{tgt}}$, divide the result into patches, and map them to tokens using a learned linear projection.
These target tokens pass through the same LaCAT blocks used for scene memory construction, but each block now reads its stored memory through the apply operation of \cref{eq_lact_apply}.
The output tokens are decoded into RGB patches and reassembled into the target image $\hat{\mathbf{I}}^{\mathrm{tgt}}$.
During rendering, the fast weights remain fixed and LaCAT's cross-view attention is not computed.
As a result, the neural rendering cost is unchanged from LaCT, and since point-cloud rasterization is lightweight, the total rendering cost remains nearly constant regardless of the number of input frames.
\vspace{-1ex}

\subsection{Training}
\label{sec:method_training}
\vspace{-1ex}
Our framework contains three trainable modules: the cluster classification MLP, the refinement U-Net, and the LaCAT renderer.
The two segmentation modules are supervised with binary cross-entropy against ground-truth masks:
\begin{equation}
\mathcal{L}_{\mathrm{mask}}\bigl(\hat{y},\,y\bigr)
=
-y \log \hat{y}
-
(1-y)\log(1-\hat{y}),
\label{eq:mask_loss}
\end{equation}
where $\hat{y}$ is the predicted dynamic probability and $y$ is the binary label.
Following prior work~\citep{zhang2024gslrm,jin2025lvsm}, the renderer is trained with a photometric loss between the synthesized image and the ground-truth target image:
\begin{equation}
\mathcal{L}_{\mathrm{photo}}
=
\mathcal{L}_{\mathrm{MSE}}\bigl(
\hat{\mathbf{I}}^{\mathrm{tgt}},\,
\mathbf{I}^{\mathrm{tgt}}
\bigr)
+
\lambda_{\mathrm{per}}\,
\mathcal{L}_{\mathrm{per}}\bigl(
\hat{\mathbf{I}}^{\mathrm{tgt}},\,
\mathbf{I}^{\mathrm{tgt}}
\bigr),
\label{eq:loss}
\end{equation}
where $\mathcal{L}_{\mathrm{MSE}}$ and $\mathcal{L}_{\mathrm{per}}$ are an MSE loss and a perceptual loss~\citep{johnson2016perceptual}, respectively, and $\lambda_{\mathrm{per}}$ weights the perceptual loss.
Additional training details are provided in the appendix.
\vspace{-1ex}

\begin{figure}[t]
\centering
\begin{minipage}{\linewidth}
\centering
\captionof{table}{Quantitative comparison on dynamic NVS. ``--'' denotes settings a method does not support. %
}
\label{tab:main}
\huge
\newcommand{\n}[1]{{\huge #1}}
\newcommand{\h}[1]{{\large #1}}
\setlength{\tabcolsep}{2pt}
\resizebox{\linewidth}{!}{%
\begin{tabular}{lcccccccccccccccc}
\toprule
\multirow{3}{*}[-0.8ex]{\n{Method}} & \multicolumn{8}{c}{\n{Monocular}} & \multicolumn{8}{c}{\n{Multi-view}} \\
\cmidrule(lr){2-9} \cmidrule(lr){10-17}
& \multicolumn{4}{c}{\n{DyCheck}~{\Large\citep{dycheck}}} & \multicolumn{4}{c}{\n{NVIDIA}~{\Large\citep{nvidia_dynamic}}} & \multicolumn{4}{c}{\n{Neural3D}~{\Large\citep{li2022neural3dvideo}}} & \multicolumn{4}{c}{\n{REON}~{\Large\citep{kim2026reonnvs}}} \\
\cmidrule(lr){2-5} \cmidrule(lr){6-9} \cmidrule(lr){10-13} \cmidrule(lr){14-17}
& \h{m{\Large PSNR}{\normalsize$\uparrow$}} & \h{m{\Large SSIM}{\normalsize$\uparrow$}} & \h{m{\Large LPIPS}{\normalsize$\downarrow$}} & \h{{\Large ME}t3{\Large R}{\normalsize$\downarrow$}} & \h{{\LARGE PSNR}{\normalsize$\uparrow$}} & \h{{\LARGE SSIM}{\normalsize$\uparrow$}} & \h{{\LARGE LPIPS}{\normalsize$\downarrow$}} & \h{{\Large ME}t3{\Large R}{\normalsize$\downarrow$}} & \h{{\LARGE PSNR}{\normalsize$\uparrow$}} & \h{{\LARGE SSIM}{\normalsize$\uparrow$}} & \h{{\LARGE LPIPS}{\normalsize$\downarrow$}} & \h{{\Large ME}t3{\Large R}{\normalsize$\downarrow$}} & \h{{\LARGE PSNR}{\normalsize$\uparrow$}} & \h{{\LARGE SSIM}{\normalsize$\uparrow$}} & \h{{\LARGE LPIPS}{\normalsize$\downarrow$}} & \h{{\Large ME}t3{\Large R}{\normalsize$\downarrow$}} \\
\midrule
\rowcolor{gray!15}\multicolumn{17}{c}{\n{\textbf{\textit{Optimization-based}}}} \\
\n{MoSca} {\Large\citep{lei2025mosca}} & \cellcolor{second}\n{16.41} & \cellcolor{second}\n{0.368} & \cellcolor{second}\n{0.176} & \n{0.523} & \n{18.15} & \n{0.390} & \n{0.347} & \n{0.268} & \n{--} & \n{--} & \n{--} & \n{--} & \n{--} & \n{--} & \n{--} & \n{--} \\
\n{IGS} {\Large\citep{yan2025igs}} & \n{--} & \n{--} & \n{--} & \n{--} & \n{--} & \n{--} & \n{--} & \n{--} & \n{15.46} & \n{0.416} & \n{0.596} & \n{0.568} & \n{19.25} & \n{0.509} & \n{0.459} & \n{0.412} \\
\midrule
\rowcolor{gray!15}\multicolumn{17}{c}{\n{\textbf{\textit{Feedforward}}}} \\
\n{4DGT} {\Large\citep{xu20254dgt}} & \n{12.14} & \n{0.287} & \n{0.247} & \n{0.420} & \n{14.57} & \n{0.317} & \n{0.654} & \n{0.533} & \n{--} & \n{--} & \n{--} & \n{--} & \n{--} & \n{--} & \n{--} & \n{--} \\
\n{MoVieS} {\Large\citep{2026movies}} & \n{14.26} & \n{0.354} & \n{0.193} & \cellcolor{second}\n{0.406} & \n{17.93} & \n{0.505} & \cellcolor{second}\n{0.291} & \n{0.265} & \n{--} & \n{--} & \n{--} & \n{--} & \n{--} & \n{--} & \n{--} & \n{--} \\
\n{FSM} {\Large\citep{ma2026fsm}} & \n{14.70} & \n{0.352} & \n{0.225} & \n{0.477} & \cellcolor{second}\n{20.90} & \cellcolor{second}\n{0.565} & \n{0.310} & \cellcolor{second}\n{0.167} & \n{14.58} & \n{0.477} & \n{0.632} & \n{0.433} & \n{20.04} & \n{0.511} & \cellcolor{second}\n{0.301} & \cellcolor{second}\n{0.158} \\
\n{REON} {\Large\citep{kim2026reonnvs}} & \n{--} & \n{--} & \n{--} & \n{--} & \n{--} & \n{--} & \n{--} & \n{--} & \cellcolor{second}\n{20.70} & \cellcolor{second}\n{0.627} & \cellcolor{second}\n{0.393} & \cellcolor{second}\n{0.248} & \cellcolor{second}\n{23.37} & \cellcolor{second}\n{0.615} & \n{0.311} & \n{0.219} \\
\n{Ours} & \cellcolor{first}\n{18.50} & \cellcolor{first}\n{0.415} & \cellcolor{first}\n{0.145} & \cellcolor{first}\n{0.370} & \cellcolor{first}\n{22.54} & \cellcolor{first}\n{0.715} & \cellcolor{first}\n{0.136} & \cellcolor{first}\n{0.159} & \cellcolor{first}\n{24.02} & \cellcolor{first}\n{0.811} & \cellcolor{first}\n{0.136} & \cellcolor{first}\n{0.226} & \cellcolor{first}\n{26.67} & \cellcolor{first}\n{0.762} & \cellcolor{first}\n{0.143} & \cellcolor{first}\n{0.128} \\
\bottomrule
\end{tabular}%
}

\end{minipage}

\vspace{0.8em}

\includegraphics[width=\linewidth]{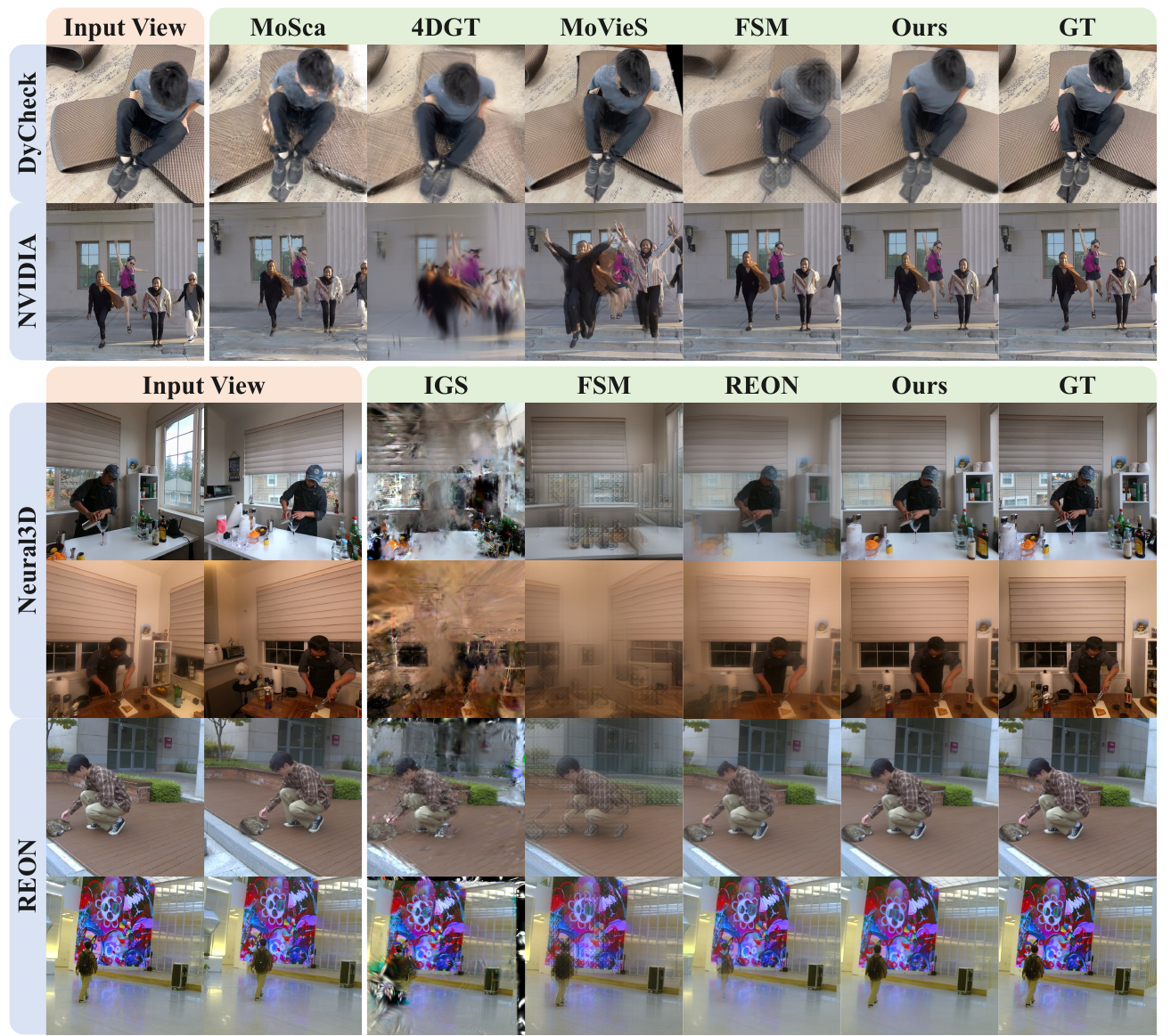}
\caption{Qualitative comparison on dynamic novel-view synthesis.}
\label{fig:dynamic_nvs}
\vspace{-2ex}
\end{figure}

\begin{figure}[t]
\centering
\begin{minipage}{\linewidth}
\centering
\captionof{table}{Quantitative results on dynamic region segmentation. %
}
\label{tab:masking}
\small
\setlength{\tabcolsep}{4pt}
\resizebox{\linewidth}{!}{%
\begin{tabular}{l*{10}{>{\large}c}}
\toprule
\multirow{2}{*}[-0.6ex]{\large Method} & \multicolumn{4}{c}{DAVIS16-M~{\scriptsize\citep{davis_16}}} & \multicolumn{4}{c}{DAVIS17-M~{\scriptsize\citep{davis_17}}} & \multirow{2}{*}[-0.3ex]{\small Time (s)$\downarrow$} \\
\cmidrule(lr){2-5} \cmidrule(lr){6-9}
& \small $\mathcal{J}$-Mean$\uparrow$ & \small $\mathcal{J}$-Recall$\uparrow$ & \small $\mathcal{F}$-Mean$\uparrow$ & \small $\mathcal{F}$-Recall$\uparrow$ & \small $\mathcal{J}$-Mean$\uparrow$ & \small $\mathcal{J}$-Recall$\uparrow$ & \small $\mathcal{F}$-Mean$\uparrow$ & \small $\mathcal{F}$-Recall$\uparrow$ & \\
\midrule
SegAnyMo~{\scriptsize\citep{huang2025seganymo}} & 0.7556 & 0.7859 & \cellcolor{first}0.8168 & \cellcolor{second}0.8354 & 0.7541 & 0.7984 & \cellcolor{second}0.7912 & \cellcolor{second}0.8227 & 226 \\
VGGT4D~{\scriptsize\citep{hu2026vggt4d}} & 0.5856 & 0.6048 & 0.4908 & 0.5218 & 0.5478 & 0.6165 & 0.4582 & 0.4937 & 95 \\
GeoMotion~{\scriptsize\citep{he2026geomotion}} & \cellcolor{second}0.7595 & \cellcolor{second}0.8775 & 0.7046 & 0.8138 & \cellcolor{second}0.7824 & \cellcolor{second}0.8985 & 0.7159 & 0.8151 & \cellcolor{second}16 \\
Ours & \cellcolor{first}0.8139 & \cellcolor{first}0.9266 & \cellcolor{second}0.7876 & \cellcolor{first}0.9021 & \cellcolor{first}0.8342 & \cellcolor{first}0.9353 & \cellcolor{first}0.8068 & \cellcolor{first}0.9099 & \cellcolor{first}3.4 \\
\bottomrule
\end{tabular}%
}

\end{minipage}

\vspace{0.8em}

\includegraphics[width=\linewidth]{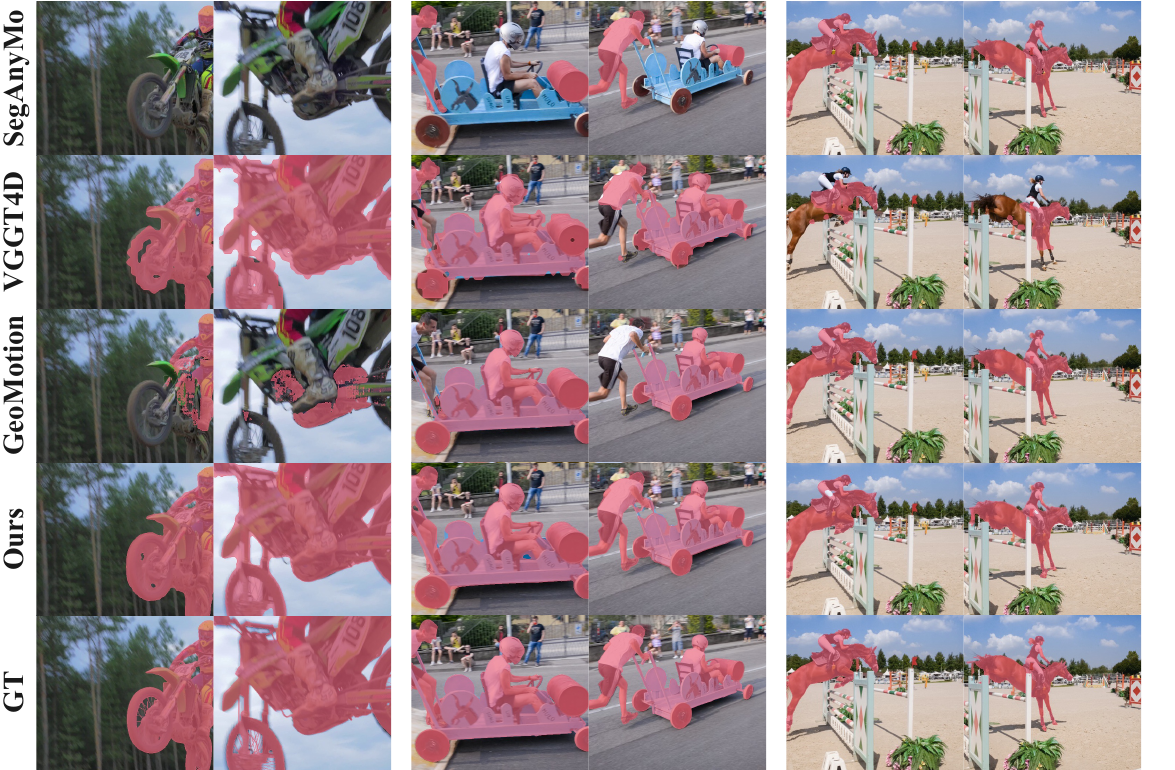}
\caption{Qualitative comparison of dynamic region segmentation on DAVIS16-M {\tiny\citep{davis_16}}.}
\label{fig:dynamic_mask}
\vspace{-3ex}
\end{figure}

\section{Experiments}
\label{sec:experiment}
\vspace{-1ex}

\subsection{Experimental Setup}
\label{sec:exp_setup}
\vspace{-1ex}
\paragraph{Datasets and Metrics.}
We evaluate the novel-view synthesis performance of our framework on two monocular benchmarks, DyCheck~\citep{dycheck} and NVIDIA~\citep{nvidia_dynamic}, and two multi-view benchmarks, Neural3D~\citep{li2022neural3dvideo} and REON~\citep{kim2026reonnvs}, each with two input views.
We report PSNR, SSIM, and LPIPS. We additionally report MEt3R~\citep{asim2025met3r}, which measures multi-view consistency by registering an image pair with a stereo foundation model~\citep{wang2024dust3r} and comparing their features in the overlapping region.
Dynamic region segmentation is evaluated on DAVIS16-M~\citep{davis_16} and DAVIS17-M~\citep{davis_17}, where we report the mean and recall of the region similarity $\mathcal{J}$ and the boundary accuracy $\mathcal{F}$ at 512 resolution.
For ablation, we use NVIDIA~\citep{nvidia_dynamic}, which provides ground-truth motion masks, and RealEstate10K~\citep{re10k} to evaluate the renderer independently of segmentation.
All evaluations are conducted on a single NVIDIA H200 GPU.
Additional evaluation details are provided in the appendix.
\vspace{-2ex}

\paragraph{Baselines.}
We compare \ours against optimization-based and feedforward methods.
MoSca~\citep{lei2025mosca} and IGS~\citep{yan2025igs} are optimization-based methods for the monocular and multi-view settings, respectively.
Among feedforward methods, 4DGT~\citep{xu20254dgt} and MoVieS~\citep{2026movies} support monocular input, REON~\citep{kim2026reonnvs} supports multi-view input, and FSM~\citep{ma2026fsm} runs in both settings.
For dynamic region segmentation, we compare SegAnyMo~\citep{huang2025seganymo}, VGGT4D~\citep{hu2026vggt4d}, and GeoMotion~\citep{he2026geomotion}.\looseness=-1\par

\subsection{Dynamic Novel-View Synthesis}
\label{sec:exp_nvs}
\vspace{-1ex}

\cref{tab:main} and \cref{fig:dynamic_nvs} summarize the comparison.
Our single framework achieves the best image quality and multi-view consistency across all four benchmarks under both monocular and multi-view input settings.
For monocular inputs, it surpasses the best feedforward baseline by 3.8\,dB mPSNR on DyCheck~\citep{dycheck} and 1.6\,dB PSNR on NVIDIA~\citep{nvidia_dynamic}.
This advantage carries over to multi-view inputs, reaching +3.3\,dB PSNR on Neural3D~\citep{li2022neural3dvideo} and +3.3\,dB on REON~\citep{kim2026reonnvs}.
Beyond image quality, \ours also achieves the lowest MEt3R on every benchmark, indicating stronger multi-view consistency.
Optimization-based methods~\citep{lei2025mosca,yan2025igs} tend to overfit to sparse input views, degrading both multi-view consistency and novel-view rendering quality.
Notably, FSM~\citep{ma2026fsm}, which reconstructs the scene implicitly without explicit geometry, loses consistency under large viewpoint changes in DyCheck, yielding the worst MEt3R among feedforward methods on DyCheck despite its high PSNR. 
In contrast, \ours combines an explicit 3D representation with implicit synthesis, preserving strong 3D consistency while leveraging implicit synthesis for high image quality. 
\vspace{-1ex}

\begin{figure}[t]
\centering
\begin{minipage}[t]{0.36\linewidth}
\centering
\vspace{0pt}
\captionsetup{position=above,skip=3pt}
\captionof{table}{Classification unit ablation.}
\label{tab:ablation_cluster}
\small
\setlength{\tabcolsep}{4pt}
\providecommand{\nv}[1]{{\fontsize{10}{12}\selectfont #1}}
\resizebox{\linewidth}{!}{%
\begin{tabular}{lccc}
\toprule
\multicolumn{1}{c}{\multirow{2}{*}[-0.8ex]{\shortstack[c]{Unit}}} & \multicolumn{3}{c}{DAVIS16-M{\tiny\citep{davis_16}}} \\
\cmidrule(lr){2-4}
& $\mathcal{J}\&\mathcal{F}\uparrow$ & $\mathcal{J}\uparrow$ & $\mathcal{F}\uparrow$ \\
\midrule
Token & \nv{0.7092} & \nv{0.7207} & \nv{0.6978} \\
Cluster & \cellcolor{first}\nv{0.8007} & \cellcolor{first}\nv{0.8139} & \cellcolor{first}\nv{0.7876} \\
\bottomrule
\end{tabular}%
}

\vspace{1ex}

\captionsetup{position=above,skip=3pt}
\captionof{table}{Ablation on masking.}
\label{tab:ablation_mask}
\small
\setlength{\tabcolsep}{4pt}
\providecommand{\nv}[1]{{\fontsize{10}{12}\selectfont #1}}
\resizebox{\linewidth}{!}{%
\begin{tabular}{lccc}
\toprule
\multicolumn{1}{c}{\multirow{2}{*}[-0.8ex]{Mask}} & \multicolumn{3}{c}{NVIDIA{\tiny\citep{nvidia_dynamic}}} \\
\cmidrule(lr){2-4}
& PSNR$\uparrow$ & SSIM$\uparrow$ & LPIPS$\downarrow$ \\
\midrule
None & \nv{19.89} & \nv{0.626} & \nv{0.237} \\
Ours & \cellcolor{second}\nv{23.50} & \cellcolor{second}\nv{0.670} & \cellcolor{second}\nv{0.135} \\
GT mask & \cellcolor{first}\nv{23.61} & \cellcolor{first}\nv{0.676} & \cellcolor{first}\nv{0.133} \\
\bottomrule
\end{tabular}%
}

\end{minipage}\hfill
\begin{minipage}[t]{0.62\linewidth}
\centering
\vspace{5pt}
\includegraphics[width=\linewidth]{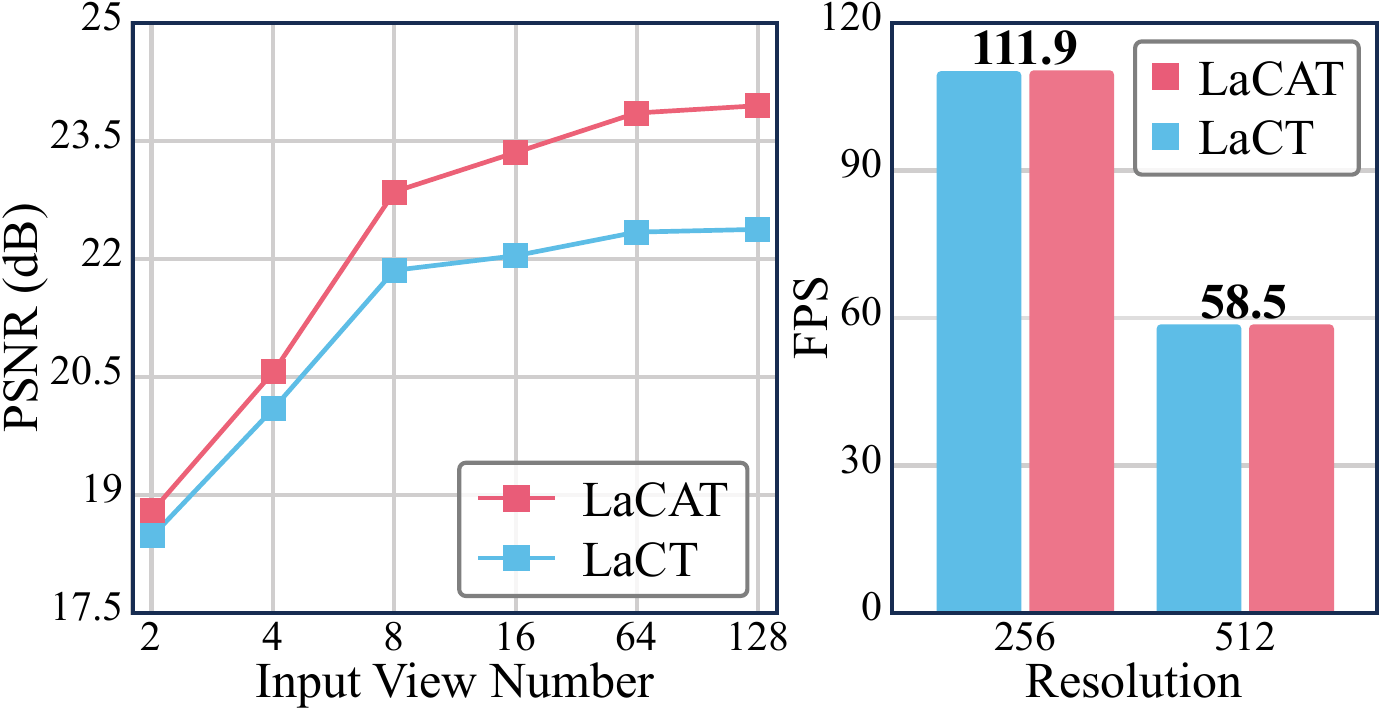}
\captionsetup{skip=3pt}
\caption{Rendering quality and speed of LaCT~\citep{zhang2026lact} and our proposed LaCAT.}
\label{fig:uta_graph}
\end{minipage}
\end{figure}

\begin{figure}[t]
\centering
\begin{minipage}[t]{0.43\linewidth}
\centering
\vspace{0pt}
\captionsetup{position=above,skip=3pt}
\captionof{table}{Cluster readout ablation.}
\label{tab:readout_learned}
\huge
\setlength{\tabcolsep}{4pt}
\renewcommand{\arraystretch}{1.1}
\resizebox{\linewidth}{!}{%
\begin{tabular}{ll*{3}{>{\Huge}c}}
\toprule
\multirow{2}{*}[-0.6ex]{Backbone} & \multirow{2}{*}[-0.6ex]{Readout} & \multicolumn{2}{c}{$\mathcal{J}\&\mathcal{F}\uparrow$} & {\huge\multirow{2}{*}[-0.6ex]{Time (s)$\downarrow$}} \\
\cmidrule(lr){3-4}
& & {\LARGE DAVIS16-M} & {\LARGE DAVIS17-M} & \\
\midrule
\multirow{2}{*}{VGGT} & Training-free & 0.7121 & 0.7027 & 4.70 \\
& Learned (Ours) & \cellcolor{first}0.7763 & \cellcolor{first}0.8064 & \cellcolor{first}0.028 \\
\midrule
\multirow{2}{*}{$\pi^3$} & Training-free & 0.7255 & 0.6825 & 3.49 \\
& Learned (Ours) & \cellcolor{first}0.7952 & \cellcolor{first}0.8130 & \cellcolor{first}0.028 \\
\midrule
\multirow{2}{*}{VGGT-$\Omega$} & Training-free & 0.5882 & 0.5828 & 2.12 \\
& Learned (Ours) & \cellcolor{first}0.8007 & \cellcolor{first}0.8205 & \cellcolor{first}0.028 \\
\bottomrule
\end{tabular}%
}

\end{minipage}\hfill
\begin{minipage}[t]{0.56\linewidth}
\centering
\vspace{0pt}
\captionsetup{position=above,skip=3pt}
\captionof{table}{Geometry backbone ablation.}
\label{tab:ablation_backbone}
\huge
\setlength{\tabcolsep}{4pt}
\renewcommand{\arraystretch}{1.6}
\resizebox{\linewidth}{!}{%
\begin{tabular}{l*{6}{>{\Huge}c}}
\toprule
\multirow{2}{*}[-0.6ex]{Backbone} & \multicolumn{2}{c}{Segmentation ($\mathcal{J}\&\mathcal{F}\uparrow$)} & \multicolumn{4}{c}{Rendering (PSNR$\uparrow$)} \\
\cmidrule(lr){2-3} \cmidrule(lr){4-7}
& {\LARGE DAVIS16-M} & {\LARGE DAVIS17-M} & {\LARGE DyCheck} & {\LARGE NVIDIA} & {\LARGE Neural3D} & {\LARGE REON} \\
\midrule
VGGT & 0.7763 & 0.8064 & 15.10 & \cellcolor{second}22.20 & 22.64 & \cellcolor{second}25.65 \\
$\pi^3$ & \cellcolor{second}0.7952 & \cellcolor{second}0.8130 & \cellcolor{second}16.95 & 21.54 & \cellcolor{second}23.14 & 24.55 \\
VGGT-$\Omega$ & \cellcolor{first}0.8007 & \cellcolor{first}0.8205 & \cellcolor{first}18.38 & \cellcolor{first}22.23 & \cellcolor{first}23.27 & \cellcolor{first}26.67 \\
\bottomrule
\end{tabular}%
}

\end{minipage}
\vspace{-2ex}
\end{figure}

\subsection{Dynamic Region Segmentation}
\label{sec:exp_detection}
\vspace{-1ex}
\cref{tab:masking} compares our dynamic region segmentation with other pipelines on DAVIS16-M~\citep{davis_16} and DAVIS17-M~\citep{davis_17}.
Reported time is the average per-sequence wall-clock time on DAVIS16-M, whose sequences have 68 frames on average, including the forward pass of all off-the-shelf models and geometric backbones.
SegAnyMo~\citep{huang2025seganymo} runs BootsTAP~\citep{doersch2024bootstap} for long-range tracks, Depth-Anything~\citep{yang2024depthanything} for depth, DINOv2~\citep{oquab2023dinov2} for semantic features, and SAM2~\citep{ravi2024sam2} for mask densification.
SAM2 gives it strong boundaries, and its reliance on many external models makes it the slowest.
VGGT4D~\citep{hu2026vggt4d} and GeoMotion~\citep{he2026geomotion} both read the internals of a geometric foundation model.
VGGT4D mines Gram similarity statistics from the global attention layers of VGGT~\citep{wang2025vggt} without any training, limiting its accuracy.
GeoMotion learns a per-pixel decoder over $\pi^3$~\citep{wang2026pi3} features together with RAFT~\citep{teed2020raft} optical flow.
Yet, deciding each pixel independently leaves coarse boundaries and partial coverage of dynamic regions.
In contrast, our segmentation classifies semantically coherent clusters with a learned small MLP and refines them with a CNN UNet on top of VGGT-$\Omega$ features that our pipeline already computes for geometry. 
This avoids dependence on off-the-shelf optical flow or segmentation models.
Consequently, as shown in~\cref{fig:dynamic_mask}, our framework enables accurate segmentation while running faster.

\begin{figure}[t]
\centering
\begin{minipage}[t]{0.58\linewidth}
\centering
\vspace{0pt}
\captionsetup{position=above,skip=3pt}
\captionof{table}{LaCAT ablation.}
\label{tab:ablation_lacat}
\huge
\setlength{\tabcolsep}{4pt}
\renewcommand{\arraystretch}{0.95}
\resizebox{\linewidth}{!}{%
\begin{tabular}{lcccccc}
\toprule
\multicolumn{1}{c}{\multirow{2}{*}[-0.4ex]{\shortstack[c]{Update Rule}}} & \multicolumn{3}{c}{{\huge RE10K}{\large~\citep{re10k}}} & \multicolumn{3}{c}{{\huge NVIDIA}{\large~\citep{nvidia_dynamic}}} \\
\cmidrule(lr){2-4} \cmidrule(lr){5-7}
& {\LARGE PSNR$\uparrow$} & {\LARGE SSIM$\uparrow$} & {\LARGE LPIPS$\downarrow$} & {\LARGE PSNR$\uparrow$} & {\LARGE SSIM$\uparrow$} & {\LARGE LPIPS$\downarrow$} \\
\midrule
{\LARGE LaCT{\large\citep{zhang2026lact}}} & 22.31 & 0.650 & 0.261 & 21.27 & 0.449 & 0.467 \\
{\LARGE \rev{CrossAttn + LaCT}} & \rev{22.38} & \rev{0.678} & \rev{0.245} & \rev{21.31} & \rev{0.451} & \rev{0.472} \\
{\LARGE LaCAT ($\gamma=0$)} & 22.76 & 0.689 & 0.217 & 21.44 & 0.473 & 0.453 \\
{\LARGE LaCAT ($a_j$ only)} & 23.31 & 0.706 & 0.208 & 21.67 & 0.457 & 0.464 \\
{\LARGE LaCAT (intra)} & \cellcolor{second}23.79 & \cellcolor{second}0.724 & \cellcolor{second}0.193 & \cellcolor{second}21.79 & \cellcolor{first}0.486 & \cellcolor{second}0.446 \\
{\LARGE LaCAT (full)} & \cellcolor{first}24.12 & \cellcolor{first}0.734 & \cellcolor{first}0.180 & \cellcolor{first}21.86 & \cellcolor{first}0.486 & \cellcolor{first}0.440 \\
\bottomrule
\end{tabular}%
}

\end{minipage}\hfill
\begin{minipage}[t]{0.39\linewidth}
\centering
\vspace{0pt}
\captionsetup{position=above,skip=8pt}
\captionof{table}{Point attribute ablation.}
\label{tab:ablation_attr}
\huge
\setlength{\tabcolsep}{4pt}
\renewcommand{\arraystretch}{1.38}
\resizebox{\linewidth}{!}{%
\begin{tabular}{lccc}
\toprule
\multicolumn{1}{c}{\multirow{2}{*}[-0.4ex]{\shortstack[c]{Point\\[0.5ex]Attributes}}} & \multicolumn{3}{c}{{\huge RE10K}{\large~\citep{re10k}}} \\
\cmidrule(lr){2-4}
& {\LARGE PSNR$\uparrow$} & {\LARGE SSIM$\uparrow$} & {\LARGE LPIPS$\downarrow$} \\
\midrule
RGB only & 20.37 & 0.643 & 0.307 \\
+ viewing direction & \cellcolor{second}21.12 & \cellcolor{second}0.657 & \cellcolor{second}0.283 \\
+ depth & \cellcolor{first}21.23 & \cellcolor{first}0.660 & \cellcolor{first}0.279 \\
\bottomrule
\end{tabular}%
}

\end{minipage}
\vspace{-2ex}
\end{figure}

\subsection{Ablation and Analysis}
\label{sec:exp_ablation}
\vspace{-1ex}

\paragraph{Dynamic Region Segmentation.}
We ablate the dynamic region segmentation in terms of the unit of classification, its effect on rendering, and the learned cluster readout.
\cref{tab:ablation_cluster} compares tokens and clusters as the unit of classification.
Token-level classification underperforms on all metrics, indicating less stable predictions, whereas cluster-level classification provides more consistent coverage of dynamic regions.
\cref{tab:ablation_mask} evaluates how dynamic masking affects point cloud construction and the resulting rendering quality.
Our mask prevents dynamic geometry from accumulating across time, improving rendering quality over using no mask and nearly matching the results obtained with the ground-truth mask.
\rev{To isolate the benefit of the learned cluster readout, \cref{tab:readout_learned} keeps the clusters and the refinement U-Net fixed and replaces our readout with a training-free readout based on the attention score of VGGT4D~\citep{hu2026vggt4d}.
Our learned readout achieves higher $\mathcal{J}\&\mathcal{F}$ on both benchmarks for all three backbones and runs much faster, since it requires only a single MLP pass per cluster.}
\vspace{-1.5ex}

\paragraph{\rev{Geometry Backbone.}}
\rev{We change the geometry backbone of \ours from VGGT-$\Omega$ to $\pi^3$~\citep{wang2026pi3} or VGGT~\citep{wang2025vggt}, which then provide the depth, camera poses, and features for segmentation.
For each backbone, we retrain only the small classification MLP.
The refinement U-Net and the renderer do not take backbone features as input, so we can reuse them without retraining.
As shown in \cref{tab:ablation_backbone}, VGGT-$\Omega$ achieves the best segmentation and rendering quality among the three backbones.
Even with the weaker geometry priors of $\pi^3$ and VGGT, our segmentation achieves higher $\mathcal{J}\&\mathcal{F}$ than the methods in \cref{tab:masking} built on the same backbone, namely GeoMotion on $\pi^3$ and VGGT4D on VGGT.
Our rendering with these backbones also achieves higher PSNR than the best baseline under the same estimated-pose setting (\cref{tab:pose_source,tab:main}) on all four benchmarks.
This shows that \ours is not tied to a specific backbone and can directly benefit from future advances in geometric foundation models.}

\paragraph{LaCAT.}
We ablate the design of LaCAT in \cref{tab:ablation_lacat}, using 128 input views on RealEstate10K and the same protocol as the main comparison on NVIDIA.
As described in~\cref{eq:lacat_update}, LaCAT stores, at each input query $q_j$, the value $v_j$ augmented with the attention output $a_j$ that this query receives from the other input tokens.
Compared to LaCAT (full), storing $v_j$ alone without the attention output ($\gamma=0$) or storing $a_j$ alone without the value ($a_j$ only) both degrade the results.
Moreover, restricting the attention to tokens within the same view (intra) also falls short of LaCAT (full), showing that the cross-view exchange is beneficial.
\rev{Applying cross-view attention to the input tokens followed by a standard LaCT update (CrossAttn + LaCT) improves only marginally over LaCT, while even LaCAT (intra) outperforms it.
This shows that the gain comes from placing the attention output inside the regression target.}
\cref{fig:uta_graph} further shows that this gain over LaCT holds consistently as the number of input views grows, while both run at the same FPS in the rendering stage, confirming that the attention in the update step adds no rendering cost.
Finally, \cref{tab:ablation_attr} with 8 input views shows that adding viewing direction and depth to the target-view conditioning map improves rendering quality over RGB alone.
\vspace{-1.5ex}

\section{Conclusion}
\label{sec:conclusion}
\vspace{-1.5ex}

We introduced \ours{}, a feedforward dynamic NVS framework that combines the multi-view consistency of an explicit 4D point cloud with the rendering fidelity of implicit image synthesis.
Given an input video, \ours{} builds a 4D point cloud and reusable scene memory, then synthesizes target images from the point-cloud projection and scene memory.
To construct the point cloud, we propose efficient and accurate dynamic region segmentation that reuses frozen geometric foundation model features without off-the-shelf optical flow or segmentation models.
We further introduce LaCAT, enabling direct cross-view interaction during memory construction to improve rendering quality without increasing per-view neural rendering cost.
Reusing both representations separates scene construction from rendering, sharing the preparation cost across viewing trajectories.
Experiments demonstrate state-of-the-art rendering quality and multi-view consistency in monocular and multi-view settings, with 58 FPS rendering at 512 resolution after scene construction, marking a step toward interactive, immersive applications.
\vspace{-1.5ex}

\paragraph{Limitation.}
Like prior deterministic dynamic NVS approaches~\citep{xu20254dgt,2026movies,ma2026fsm,kim2026reonnvs}, our method produces blurry artifacts in unseen regions, and its quality depends on the accuracy of the geometric foundation model. We discuss these limitations and future directions further in the appendix.

\clearpage

\subsection*{AI use statement}
In this work, we used generative AI tools for translation assistance and for implementing parts of the experimental code.
The research direction, the method, and the experimental design were developed by the authors without generative AI, and no such tools were used to derive or verify mathematical statements, to build the conceptual framework, to form or refine hypotheses, to prepare or clean datasets, or to analyze and interpret the results.
Synthetic data generation does not apply to this work.
Additionally, we used generative AI tools for drafting and revising portions of the manuscript, improving readability, and refining its structure.
We have reviewed all AI-assisted work: AI-assisted code was verified and tested by the authors, and all AI-assisted text was checked for accuracy and consistency with our research.
We take responsibility for the final content of this work, including text, claims, or artifacts produced with the aid of generative AI.

\subsection*{Ethics statement}
All datasets used in this study were used in accordance with their respective terms of use.
We acknowledge the dataset creators and cite the original publications.
We consider the potential for misuse to be limited, as our method focuses on synthesizing novel viewpoints of captured scenes.

\subsection*{Reproducibility statement}
\cref{sec:method} describes the framework and \cref{sec:method_training} the training objectives.
\cref{sec:app_implementation} provides the training datasets, architectural details, and training configurations, \cref{sec:app_formulation} the full formulation of LaCAT, and \cref{sec:exp_setup,sec:app_evaluation} the benchmarks and evaluation protocols for our method and all baselines.
We plan to release the code and trained models after publication.

\bibliography{iclr2027_conference}
\bibliographystyle{iclr2027_conference}

\clearpage
\appendix
\section{Appendix}
\label{sec:appendix}

\subsection{Additional Implementation Details}
\label{sec:app_implementation}
Our renderer consists of 24 LaCAT blocks.
Each block takes tokens of dimension $d = 768$, and images are tokenized with a patch size of $p = 8$.
Except for the update rule, all architectural details follow LaCT~\citep{zhang2026lact}.
The renderer is trained in two stages.
In the first stage, we train at 128 resolution for 100K steps on the static datasets, RealEstate10K~\citep{re10k} and DL3DV~\citep{dl3dv}, with 8 input views and 8 target views per scene and a total batch size of 64.
In the second stage, we fine-tune at 512 resolution for 20K steps on the mixture of the static datasets and Stereo4D~\citep{jin2025stereo4d}, with a total batch size of 16.
Both stages use the AdamW optimizer~\citep{loshchilov2019adamw} with $\beta_1 = 0.9$ and $\beta_2 = 0.95$, and a cosine learning rate schedule whose peak learning rate is 4e-4 in the first stage and 1e-4 in the second.
We set the perceptual loss weight to $\lambda_{\mathrm{per}} = 0.5$ in both training stages.
All training runs on 4 NVIDIA H200 GPUs.

The cluster classifier is a three-layer MLP with a hidden dimension of 512, which takes as input the 1024-dimensional mean feature of each cluster from the global attention layer of VGGT-$\Omega$.
The refinement network is a four-scale CNN UNet~\citep{ronneberger2015unet} with 32 base channels, which takes the image, the coarse mask, and the normalized disparity as a 5-channel input at 512 resolution.
For clustering, we apply average-linkage agglomerative clustering~\citep{mullner2011agglomerative} on the cosine distance of L2-normalized encoder features with a merge threshold of 0.4.
A cluster is marked dynamic when its predicted probability exceeds $\tau = 0.5$, and the refined mask is binarized at 0.5.
Both modules are trained separately on YouTube-VOS 2019~\citep{ytvos} and SA-V~\citep{ravi2024sam2}.
We manually filter the training samples to retain only those whose annotated objects move within the sampled frames.
A cluster is labeled dynamic when more than half of its area is covered by the ground-truth mask, and the refinement network is trained on the coarse mask derived from the ground truth.
Each module is trained for 5K steps with a total batch size of 16 on 2 A100 GPUs, using AdamW~\citep{loshchilov2019adamw} with a peak learning rate of 1e-3 and a cosine schedule.

\subsection{Formulation of LaCAT}
\label{sec:app_formulation}
We give the update rules behind the simplified forms in \cref{sec:method_memory}.
LaCT~\citep{zhang2026lact} updates the fast weights $W$ over a chunk of $N$ input tokens as
\begin{equation}
W \leftarrow W - \nabla_{W} \sum_{j=1}^{N} \eta_j\, \mathcal{L}\big(f_W(k_j),\ v_j\big),
\label{eq:app_lact_update}
\end{equation}
where $\mathcal{L}$ is the loss between the prediction and the value, and $\eta_j$ is a per-token learning rate predicted from the token.
LaCAT changes the fitted pair from $(k_j, v_j)$ to $(q_j,\ v_j + \gamma a_j)$:
\begin{equation}
W \leftarrow W - \nabla_{W} \sum_{j=1}^{N} \eta_j\, \mathcal{L}\big(f_W(q_j),\ v_j + \gamma\, a_j\big),
\qquad
a_j = \mathrm{Attn}\big(q_j,\ K,\ V\big),
\label{eq:app_lacat_update}
\end{equation}
where $K$ and $V$ stack the keys and values of all input tokens, and $\gamma$ is a learnable scalar per block initialized at zero, so that LaCAT starts from LaCT with query addressing.
The loss, the optimizer, the per-token learning rates, and the apply operation $o_j = f_W(q_j)$ are those of LaCT, and the attention is computed once per scene during the update.

\subsection{Additional Evaluation Details}
\label{sec:app_evaluation}
For novel-view synthesis, all methods receive the same input frames, target views, and camera parameters.
The comparison in \cref{tab:main} uses ground-truth camera poses on DyCheck~\citep{dycheck}, NVIDIA~\citep{nvidia_dynamic}, and Neural3D~\citep{li2022neural3dvideo}, which provide them. REON~\citep{kim2026reonnvs} provides no ground-truth camera poses, so we estimate the cameras with VGGT-$\Omega$~\citep{wang2026vggtomega}. For all other experiments, the input cameras are estimated by running the geometry backbone on the input frames only, and on the benchmarks with ground-truth poses, the target cameras are obtained by aligning these poses to the estimated coordinate frame with a Sim(3) transformation.
DyCheck~\citep{dycheck} is evaluated following prior work~\citep{yang2026neoverse,kim2026c4g}, by sampling 32 frames with a stride of 2 as input and rendering the other two cameras at the same timesteps.
For NVIDIA~\citep{nvidia_dynamic}, we follow prior work~\citep{gao2021dynamic,liu2023robust,liang2025btimer,2026movies} and sample 12 input views in a round-robin style, where the $i$-th frame comes from the $i$-th camera at timestep $i$, and the remaining 11 cameras serve as targets.
For the masking ablation in \cref{tab:ablation_mask}, we exclude the NVIDIA scenes whose ground-truth motion masks cover only part of the moving objects.
For the multi-view benchmarks, Neural3D~\citep{li2022neural3dvideo} takes cam09 and cam02 as input and cam00 as the target, and REON~\citep{kim2026reonnvs} uses the two outer cameras as input and the center camera as the target, both over 64 timesteps.
On the REON benchmark, all methods are evaluated on the 19 scenes for which REON results are available, with the 256-resolution ground truth upsampled to 512.
For MEt3R~\citep{asim2025met3r} evaluation, we compare the synthesized target view with the input view at the same timestep.
For dynamic region segmentation, following prior work~\citep{huang2025seganymo,hu2026vggt4d,he2026geomotion}, DAVIS16-M and DAVIS17-M consist of the sequences with moving objects in the validation sets of DAVIS16~\citep{davis_16} and DAVIS17~\citep{davis_17}.
All frames are 512 resolution, and reported time is the average per-sequence inference time on DAVIS16-M.
Due to limited computational resources, the LaCAT and point attribute ablations use a smaller renderer with 12 LaCAT blocks and a patch size of 16, trained at 256 resolution for 60K steps with 8 input and 8 target views, and evaluated with 128 and 8 input views, respectively.
The FPS measurements in~\cref{fig:uta_graph} instead use the full-size model with 24 blocks and a patch size of 8.

\subsection{Additional Experiments and Discussions}

\subsubsection{Ablation on the Classification Unit}
\cref{tab:ablation_cluster_full} extends the classification unit ablation to DAVIS17-M~\citep{davis_17} and reports recall as well, where classifying clusters again outperforms classifying tokens on every metric.
Both variants read identical features and differ only in what they assign a label to, so the gap isolates the unit of decision from the quality of the representation.
Since motion belongs to objects rather than individual tokens, grouping the classification decision over semantically coherent regions aligns the prediction granularity with the level at which the target property is defined, yielding cleaner and more consistent mask assignments.

\begin{figure}[t]
\centering
\begin{minipage}[t]{0.53\linewidth}
\centering
\vspace{0pt}
\captionsetup{position=above,skip=3pt}
\captionof{table}{Classification unit ablation.}
\label{tab:ablation_cluster_full}
\vspace{1.5ex}
\small
\setlength{\tabcolsep}{4pt}
\resizebox{\linewidth}{!}{%
\begin{tabular}{lcccc}
\toprule
\multicolumn{1}{c}{\multirow{2}{*}[-0.8ex]{\shortstack[c]{Classification\\Unit}}} & \multicolumn{4}{c}{DAVIS17-M{\tiny\citep{davis_17}}} \\
\cmidrule(lr){2-5}
& $\mathcal{J}$-Mean$\uparrow$ & $\mathcal{J}$-Recall$\uparrow$ & $\mathcal{F}$-Mean$\uparrow$ & $\mathcal{F}$-Recall$\uparrow$ \\
\midrule
Token & 0.7720 & 0.8407 & 0.7410 & 0.8124 \\
Cluster (Ours) & \cellcolor{first}0.8342 & \cellcolor{first}0.9353 & \cellcolor{first}0.8068 & \cellcolor{first}0.9099 \\
\bottomrule
\end{tabular}%
}
\end{minipage}\hfill
\begin{minipage}[t]{0.43\linewidth}
\centering
\vspace{0pt}
\captionsetup{position=above,skip=3pt}
\captionof{table}{Global attention layer ablation.}
\label{tab:ablation_layer}
\vspace{0ex}
\small
\setlength{\tabcolsep}{4pt}
\resizebox{\linewidth}{!}{%
\begin{tabular}{ccccc}
\toprule
\multicolumn{1}{c}{\multirow{2}{*}[-0.8ex]{\shortstack[c]{Global\\layer}}} & \multicolumn{4}{c}{DAVIS16-M{\tiny\citep{davis_16}}} \\
\cmidrule(lr){2-5}
& $\mathcal{J}$-Mean$\uparrow$ & $\mathcal{J}$-Recall$\uparrow$ & $\mathcal{F}$-Mean$\uparrow$ & $\mathcal{F}$-Recall$\uparrow$ \\
\midrule
4 & 0.7596 & 0.8636 & 0.7224 & 0.8050 \\
11 & \cellcolor{second}0.8114 & \cellcolor{second}0.9201 & \cellcolor{second}0.7674 & \cellcolor{second}0.8606 \\
17 & 0.7922 & 0.9101 & 0.7550 & 0.8457 \\
23 & \cellcolor{first}0.8139 & \cellcolor{first}0.9266 & \cellcolor{first}0.7876 & \cellcolor{first}0.9021 \\
\bottomrule
\end{tabular}%
}
\end{minipage}
\end{figure}

\begin{table}[h]
\centering
\caption{Feature readout ablation.}
\label{tab:ablation_readout}
\small
\setlength{\tabcolsep}{4pt}
\resizebox{0.8\linewidth}{!}{%
\begin{tabular}{lccccc}
\toprule
\multicolumn{1}{c}{\multirow{2}{*}[-0.8ex]{Readout}} & \multicolumn{4}{c}{DAVIS16-M{\tiny\citep{davis_16}}} & \multicolumn{1}{c}{\multirow{2}{*}[-0.8ex]{\#Param}} \\
\cmidrule(lr){2-5}
& $\mathcal{J}$-Mean$\uparrow$ & $\mathcal{J}$-Recall$\uparrow$ & $\mathcal{F}$-Mean$\uparrow$ & $\mathcal{F}$-Recall$\uparrow$ & \\
\midrule
Training-free statistics~\citep{hu2026vggt4d} & 0.4909 & 0.5264 & 0.4352 & 0.4544 & 0\,M \\
Per-pixel dense head & 0.7694 & 0.9160 & 0.7100 & 0.8138 & 82.72\,M \\
Cluster classification (Ours) & \cellcolor{first}0.8139 & \cellcolor{first}0.9266 & \cellcolor{first}0.7876 & \cellcolor{first}0.9021 & 2.74\,M \\
\bottomrule
\end{tabular}%
}
\end{table}

\subsubsection{Ablation on the Feature Readout}

\cref{tab:ablation_readout} compares three different readouts that convert global attention features of the frozen VGGT-$\Omega$~\citep{wang2026vggtomega} into a dynamic mask.
Specifically, we consider training-free Gram similarity statistics in the style of VGGT4D~\citep{hu2026vggt4d}, a per-pixel dense head consisting of six attention layers, and our cluster classification, where the two learnable readouts are trained separately.
Without any training, the statistics-based readout recovers only part of the moving objects and yields the lowest scores on every metric.
The per-pixel dense head substantially narrows this gap and reaches a high $\mathcal{J}$-Recall of 0.9160, but its $\mathcal{F}$-Mean remains at 0.7100, as deciding each pixel independently leaves coarse boundaries.
Moreover, it requires 82.72\,M trainable parameters.
In contrast, our cluster classification achieves the best results on every metric with only 2.74\,M parameters, roughly 30$\times$ fewer than the dense head, and shows clear margins on the boundary metrics.
Since all variants share the same backbone and ours uses far fewer parameters, the gain stems from the readout design itself rather than from the parameter budget, namely from classifying semantically coherent clusters instead of individual pixels.

We next fix the readout to our cluster classification and vary the global attention layer of VGGT-$\Omega$ from which the features are taken in \cref{tab:ablation_layer}.
All variants are trained from scratch under the same setting.
The shallow layer 4 performs worst, and accuracy rises sharply at layer 11.
Although layer 17 slightly underperforms layer 11, the last layer 23 achieves the best results on every metric.
We attribute this trend to deeper layers accumulating richer cross-frame relationships, which are informative for distinguishing dynamic regions.
We therefore extract features from the last layer.

\begin{table}[h]
\centering
\caption{Rendering quality in dynamic and static regions. 
}
\label{tab:region_split}
\small
\setlength{\tabcolsep}{3pt}
\resizebox{\linewidth}{!}{%
\begin{tabular}{l*{12}{>{\Large}c}}
\toprule
\multirow{3}{*}[-1.7ex]{{\Large Method}} & \multicolumn{6}{c}{{\Large NVIDIA}~\citep{nvidia_dynamic}} & \multicolumn{6}{c}{{\Large Neural3D}~\citep{li2022neural3dvideo}} \\
\cmidrule(lr){2-7} \cmidrule(lr){8-13}
& \multicolumn{3}{c}{\Large Dynamic region} & \multicolumn{3}{c}{\Large Static region} & \multicolumn{3}{c}{\Large Dynamic region} & \multicolumn{3}{c}{\Large Static region} \\
\cmidrule(lr){2-4} \cmidrule(lr){5-7} \cmidrule(lr){8-10} \cmidrule(lr){11-13}
& mPSNR$\uparrow$ & mSSIM$\uparrow$ & mLPIPS$\downarrow$ & mPSNR$\uparrow$ & mSSIM$\uparrow$ & mLPIPS$\downarrow$ & mPSNR$\uparrow$ & mSSIM$\uparrow$ & mLPIPS$\downarrow$ & mPSNR$\uparrow$ & mSSIM$\uparrow$ & mLPIPS$\downarrow$ \\
\midrule
{\Large FSM}~\citep{ma2026fsm} & \cellcolor{second}17.07 & \cellcolor{second}0.526 & \cellcolor{second}0.266 & \cellcolor{second}23.44 & \cellcolor{second}0.642 & \cellcolor{second}0.274 & 9.71 & 0.314 & 0.608 & 15.50 & 0.558 & 0.569 \\
{\Large REON}~\citep{kim2026reonnvs} & -- & -- & -- & -- & -- & -- & \cellcolor{second}22.21 & \cellcolor{second}0.678 & \cellcolor{second}0.350 & \cellcolor{second}19.16 & \cellcolor{second}0.608 & \cellcolor{second}0.434 \\
{\Large Ours} & \cellcolor{first}18.69 & \cellcolor{first}0.572 & \cellcolor{first}0.169 & \cellcolor{first}24.75 & \cellcolor{first}0.721 & \cellcolor{first}0.109 & \cellcolor{first}25.47 & \cellcolor{first}0.797 & \cellcolor{first}0.161 & \cellcolor{first}23.33 & \cellcolor{first}0.787 & \cellcolor{first}0.134 \\
\bottomrule
\end{tabular}%
}
\end{table}

\subsubsection{Rendering Quality in Dynamic and Static Regions}
\cref{tab:region_split} splits the results on NVIDIA~\citep{nvidia_dynamic} and Neural3D~\citep{li2022neural3dvideo} into dynamic and static regions.
We split each target image into dynamic and static regions using our predicted dynamic masks, applying the same masks to all methods.
\ours outperforms the feedforward baselines in both regions on every metric, as the accumulated static point cloud provides dense geometric guidance for the background, while the per-timestep dynamic points anchor moving objects at the target time.

\begin{table}[h]
\centering
\caption{Dynamic region segmentation with and without SAM2 refinement.}
\label{tab:sam2}
\small
\setlength{\tabcolsep}{4pt}
\resizebox{\linewidth}{!}{%
\begin{tabular}{lccccccccc}
\toprule
\multicolumn{1}{c}{\multirow{2}{*}[-0.8ex]{Method}} & \multicolumn{1}{c}{\multirow{2}{*}[-0.8ex]{SAM2}} & \multicolumn{4}{c}{DAVIS16-M{\tiny\citep{davis_16}}} & \multicolumn{4}{c}{DAVIS17-M{\tiny\citep{davis_17}}} \\
\cmidrule(lr){3-6} \cmidrule(lr){7-10}
& & $\mathcal{J}$-Mean$\uparrow$ & $\mathcal{J}$-Recall$\uparrow$ & $\mathcal{F}$-Mean$\uparrow$ & $\mathcal{F}$-Recall$\uparrow$ & $\mathcal{J}$-Mean$\uparrow$ & $\mathcal{J}$-Recall$\uparrow$ & $\mathcal{F}$-Mean$\uparrow$ & $\mathcal{F}$-Recall$\uparrow$ \\
\midrule
VGGT4D~\citep{hu2026vggt4d} & $\times$ & 0.5856 & 0.6048 & 0.4908 & 0.5218 & 0.5478 & 0.6165 & 0.4582 & 0.4937 \\
GeoMotion~\citep{he2026geomotion} & $\times$ & \cellcolor{second}0.7595 & \cellcolor{second}0.8775 & \cellcolor{second}0.7046 & \cellcolor{second}0.8138 & \cellcolor{second}0.7824 & \cellcolor{second}0.8985 & \cellcolor{second}0.7159 & \cellcolor{second}0.8151 \\
Ours & $\times$ & \cellcolor{first}0.8139 & \cellcolor{first}0.9266 & \cellcolor{first}0.7876 & \cellcolor{first}0.9021 & \cellcolor{first}0.8342 & \cellcolor{first}0.9353 & \cellcolor{first}0.8068 & \cellcolor{first}0.9099 \\
\midrule
SegAnyMo~\citep{huang2025seganymo} & $\checkmark$ & 0.7556 & 0.7859 & 0.8168 & 0.8354 & 0.7541 & 0.7984 & 0.7912 & 0.8227 \\
GeoMotion~\citep{he2026geomotion} & $\checkmark$ & \cellcolor{second}0.8431 & \cellcolor{second}0.9253 & \cellcolor{second}0.8234 & \cellcolor{second}0.8517 & \cellcolor{second}0.8169 & \cellcolor{second}0.8862 & \cellcolor{second}0.7943 & \cellcolor{second}0.8416 \\
Ours & $\checkmark$ & \cellcolor{first}0.8760 & \cellcolor{first}0.9699 & \cellcolor{first}0.8614 & \cellcolor{first}0.9241 & \cellcolor{first}0.8727 & \cellcolor{first}0.9492 & \cellcolor{first}0.8561 & \cellcolor{first}0.9265 \\
\bottomrule
\end{tabular}%
}
\end{table}

\subsubsection{Effect of SAM2 Refinement}
\cref{tab:sam2} reports results with SAM2~\citep{ravi2024sam2} refinement.
In \cref{tab:masking}, we evaluate GeoMotion without SAM2 refinement, since its decoder already predicts dense motion masks and it applies SAM2 only as a test-time refinement to increase their resolution. We keep SAM2 for SegAnyMo, which relies on it to turn sparse track labels into masks.
Applying the same refinement to our masks also improves accuracy, and our method remains the best under both settings.

\begin{wraptable}{r}{0.45\linewidth}
\vspace{-1\baselineskip}
\centering
\captionsetup{skip=3pt}
\caption{Effect of geometry conditioning.}
\label{tab:ablation_geometry}
\small
\setlength{\tabcolsep}{3pt}
\resizebox{\linewidth}{!}{%
\begin{tabular}{lcccc}
\toprule
\multicolumn{1}{c}{\multirow{2}{*}[-0.8ex]{Conditioning}} & \multicolumn{4}{c}{DyCheck{\tiny\citep{dycheck}}} \\
\cmidrule(lr){2-5}
& mPSNR$\uparrow$ & mSSIM$\uparrow$ & mLPIPS$\downarrow$ & MEt3R$\downarrow$ \\
\midrule
Pl\"ucker Ray & 14.36 & 0.396 & 0.249 & 0.568 \\
+ Point cloud & \cellcolor{first}17.89 & \cellcolor{first}0.428 & \cellcolor{first}0.211 & \cellcolor{first}0.465 \\
\bottomrule
\end{tabular}%
}
\vspace{-0.8\baselineskip}
\end{wraptable}

\subsubsection{Effect of Geometry Conditioning}
To isolate the contribution of explicit geometry, we compare two renderers that differ only in whether the point-cloud conditioning map is provided.
Both use the smaller renderer described in the evaluation details.
Since a renderer without geometry conditioning receives no signal about the target timestep, we evaluate both per frame on DyCheck~\citep{dycheck}, using only the input frame at the target timestep.
As shown in \cref{tab:ablation_geometry}, point-cloud conditioning improves both rendering quality and multi-view consistency. 
This is consistent with the findings of PVSM~\citep{wu2026pvsm}, which shows that point-cloud conditioning provides effective geometric guidance for implicit image synthesis.

\subsubsection{Latency Breakdown}
\cref{tab:latency} breaks down the runtime of \ours{} on a single NVIDIA H200 GPU.
The pipeline consists of two parts.
The first part depends only on the input video and runs once per scene.
It includes geometry estimation with VGGT-$\Omega$~\citep{wang2026vggtomega}, cluster classification, the CNN UNet, and the LaCAT update.
The second part depends on the target camera and runs once for every rendered view.
It includes rasterization of the 4D point cloud and the LaCAT apply and decoding step.

Because the first part is computed only once per scene, its cost is amortized over the entire output.
Each additional view therefore only adds rasterization and LaCAT apply \& decoding.
Notably, LaCAT apply \& decoding remains constant regardless of the number of input views, keeping the per-view cost nearly constant as the input scales.

\subsubsection{Effect of Camera Pose Source}
\rev{\cref{tab:pose_source} additionally evaluates all methods with input cameras estimated by VGGT-$\Omega$~\citep{wang2026vggtomega}.}
On NVIDIA~\citep{nvidia_dynamic}, MoSca degrades with GT poses because the injected VGGT-$\Omega$ depth is predicted jointly with VGGT-$\Omega$ poses and intrinsics and is consistent only with those cameras. We align the GT trajectory to the VGGT-$\Omega$ frame with one global similarity transform and use GT intrinsics, so relative poses and focal lengths differ from the cameras that produced the depth. MoSca keeps input cameras fixed and corrects only per-frame depth scale and shift, so this mismatch persists in the fused static geometry.

\begin{table}[t]
\centering
\caption{Latency breakdown.}
\label{tab:latency}
\vspace{-1ex}
\small
\setlength{\tabcolsep}{4pt}
\resizebox{\linewidth}{!}{%
\begin{tabular}{ccccccc}
\toprule
\multicolumn{1}{c}{\multirow{2}{*}[-0.8ex]{\# Input Views}} & \multicolumn{4}{c}{Once per scene (ms)} & \multicolumn{2}{c}{Per target view (ms)} \\
\cmidrule(lr){2-5} \cmidrule(lr){6-7}
& \shortstack{Geometry estimation} & \shortstack{Cluster classification} & \shortstack{CNN UNet} & \shortstack{LaCAT update} & \shortstack{Rasterization} & \shortstack{LaCAT apply \& decoding} \\
\midrule
8 & 135.26 & 83.94 & 18.80 & 572.85 & 3.02 & 12.48 \\
32 & 686.13 & 362.52 & 60.83 & 4998.67 & 4.61 & 12.48 \\
64 & 1878.73 & 686.54 & 121.39 & 15142.62 & 5.13 & 12.48 \\
\bottomrule
\end{tabular}%
}
\end{table}

\begin{table}[h]
\centering
\caption{All methods evaluated with estimated (Est.) and ground-truth (GT) camera poses.}
\label{tab:pose_source}
\small
\setlength{\tabcolsep}{3pt}
\resizebox{\linewidth}{!}{%
\begin{tabular}{llcccccccccccc}
\toprule
\multicolumn{1}{c}{\multirow{2}{*}[-0.8ex]{Method}} & \multicolumn{1}{c}{\multirow{2}{*}[-0.8ex]{Pose}} & \multicolumn{4}{c}{DyCheck{\tiny\citep{dycheck}}} & \multicolumn{4}{c}{NVIDIA{\tiny\citep{nvidia_dynamic}}} & \multicolumn{4}{c}{Neural3D{\tiny\citep{li2022neural3dvideo}}} \\
\cmidrule(lr){3-6} \cmidrule(lr){7-10} \cmidrule(lr){11-14}
& & mPSNR$\uparrow$ & mSSIM$\uparrow$ & mLPIPS$\downarrow$ & MEt3R$\downarrow$ & PSNR$\uparrow$ & SSIM$\uparrow$ & LPIPS$\downarrow$ & MEt3R$\downarrow$ & PSNR$\uparrow$ & SSIM$\uparrow$ & LPIPS$\downarrow$ & MEt3R$\downarrow$ \\
\midrule
\multirow{2}{*}{MoSca~\citep{lei2025mosca}} & Est. & 13.94 & 0.311 & 0.234 & 0.553 & 21.01 & 0.619 & 0.163 & 0.271 & -- & -- & -- & -- \\
 & GT & 16.41 & 0.368 & 0.176 & 0.523 & 18.15 & 0.390 & 0.347 & 0.268 & -- & -- & -- & -- \\
\midrule
\multirow{2}{*}{IGS~\citep{yan2025igs}} & Est. & -- & -- & -- & -- & -- & -- & -- & -- & 15.03 & 0.412 & 0.609 & 0.626 \\
 & GT & -- & -- & -- & -- & -- & -- & -- & -- & 15.46 & 0.416 & 0.596 & 0.568 \\
\midrule
\multirow{2}{*}{4DGT~\citep{xu20254dgt}} & Est. & 12.10 & 0.287 & 0.250 & 0.430 & 14.67 & 0.319 & 0.640 & 0.509 & -- & -- & -- & -- \\
 & GT & 12.14 & 0.287 & 0.247 & 0.420 & 14.57 & 0.317 & 0.654 & 0.533 & -- & -- & -- & -- \\
\midrule
\multirow{2}{*}{MoVieS~\citep{2026movies}} & Est. & 13.79 & 0.345 & 0.205 & 0.415 & 18.11 & 0.536 & 0.269 & 0.257 & -- & -- & -- & -- \\
 & GT & 14.26 & 0.354 & 0.193 & 0.406 & 17.93 & 0.505 & 0.291 & 0.265 & -- & -- & -- & -- \\
\midrule
\multirow{2}{*}{FSM~\citep{ma2026fsm}} & Est. & 14.74 & 0.357 & 0.224 & 0.476 & 20.54 & 0.544 & 0.314 & 0.168 & 14.70 & 0.488 & 0.630 & 0.436 \\
 & GT & 14.70 & 0.352 & 0.225 & 0.477 & 20.90 & 0.565 & 0.310 & 0.167 & 14.58 & 0.477 & 0.632 & 0.433 \\
\midrule
\multirow{2}{*}{REON~\citep{kim2026reonnvs}} & Est. & -- & -- & -- & -- & -- & -- & -- & -- & 20.63 & 0.625 & 0.396 & 0.251 \\
 & GT & -- & -- & -- & -- & -- & -- & -- & -- & 20.70 & 0.627 & 0.393 & 0.248 \\
\midrule
\multirow{2}{*}{\rev{Ours}} & \rev{Est.} & \rev{18.38} & \rev{0.397} & \rev{0.138} & \rev{0.371} & \rev{22.23} & \rev{0.661} & \rev{0.144} & \rev{0.164} & \rev{23.27} & \rev{0.770} & \rev{0.147} & \rev{0.226} \\
 & \rev{GT} & \rev{18.50} & \rev{0.415} & \rev{0.145} & \rev{0.370} & \rev{22.54} & \rev{0.715} & \rev{0.136} & \rev{0.159} & \rev{24.02} & \rev{0.811} & \rev{0.136} & \rev{0.226} \\
\bottomrule
\end{tabular}%
}
\end{table}

\begin{table}[h]
\centering
\caption{Evaluation at 512 and 256 resolution. FSM and REON render at 256 natively.}
\label{tab:resolution_eval}
\small
\setlength{\tabcolsep}{3pt}
\resizebox{\linewidth}{!}{%
\begin{tabular}{llcccccccccccc}
\toprule
\multicolumn{1}{c}{\multirow{2}{*}[-0.8ex]{Resolution}} & \multicolumn{1}{c}{\multirow{2}{*}[-0.8ex]{Method}} & \multicolumn{3}{c}{DyCheck{\tiny\citep{dycheck}}} & \multicolumn{3}{c}{NVIDIA{\tiny\citep{nvidia_dynamic}}} & \multicolumn{3}{c}{Neural3D{\tiny\citep{li2022neural3dvideo}}} & \multicolumn{3}{c}{REON{\tiny\citep{kim2026reonnvs}}} \\
\cmidrule(lr){3-5} \cmidrule(lr){6-8} \cmidrule(lr){9-11} \cmidrule(lr){12-14}
& & mPSNR$\uparrow$ & mSSIM$\uparrow$ & mLPIPS$\downarrow$ & PSNR$\uparrow$ & SSIM$\uparrow$ & LPIPS$\downarrow$ & PSNR$\uparrow$ & SSIM$\uparrow$ & LPIPS$\downarrow$ & PSNR$\uparrow$ & SSIM$\uparrow$ & LPIPS$\downarrow$ \\
\midrule
\multirow{3}{*}{512} & FSM~\citep{ma2026fsm} & 14.74 & 0.357 & 0.224 & 20.54 & 0.544 & 0.314 & 14.70 & 0.488 & 0.630 & 20.04 & 0.511 & 0.301 \\
 & REON~\citep{kim2026reonnvs} & -- & -- & -- & -- & -- & -- & 20.63 & 0.625 & 0.396 & 23.37 & 0.615 & 0.311 \\
 & Ours & \cellcolor{first}18.38 & \cellcolor{first}0.397 & \cellcolor{first}0.138 & \cellcolor{first}22.23 & \cellcolor{first}0.661 & \cellcolor{first}0.144 & \cellcolor{first}23.27 & \cellcolor{first}0.770 & \cellcolor{first}0.147 & \cellcolor{first}26.67 & \cellcolor{first}0.762 & \cellcolor{first}0.143 \\
\midrule
\multirow{3}{*}{256} & FSM~\citep{ma2026fsm} & 14.92 & 0.340 & 0.163 & 21.30 & 0.625 & 0.111 & 14.77 & 0.374 & 0.569 & 19.96 & 0.435 & 0.208 \\
 & REON~\citep{kim2026reonnvs} & -- & -- & -- & -- & -- & -- & 20.92 & 0.584 & 0.247 & 23.23 & 0.577 & 0.186 \\
 & Ours & \cellcolor{first}18.84 & \cellcolor{first}0.452 & \cellcolor{first}0.096 & \cellcolor{first}23.65 & \cellcolor{first}0.760 & \cellcolor{first}0.092 & \cellcolor{first}23.83 & \cellcolor{first}0.795 & \cellcolor{first}0.102 & \cellcolor{first}26.46 & \cellcolor{first}0.768 & \cellcolor{first}0.092 \\
\bottomrule
\end{tabular}%
}
\end{table}

\subsubsection{Effect of Evaluation Resolution}
FSM~\citep{ma2026fsm} and REON~\citep{kim2026reonnvs} render at 256 resolution natively, and their outputs are upsampled to 512 for the main comparison.
To rule out a bias from this upsampling, \cref{tab:resolution_eval} rescores all methods at 256 resolution by downsampling both the ground truth and the rendered images with estimated camera poses.
Scoring at 256 resolution removes the upsampling penalty, which mainly improves the LPIPS of FSM and REON, while \ours remains the best on every metric.

\begin{wrapfigure}{r}{0.4\linewidth}
\vspace{-1.5\baselineskip}
\centering
\includegraphics[width=\linewidth]{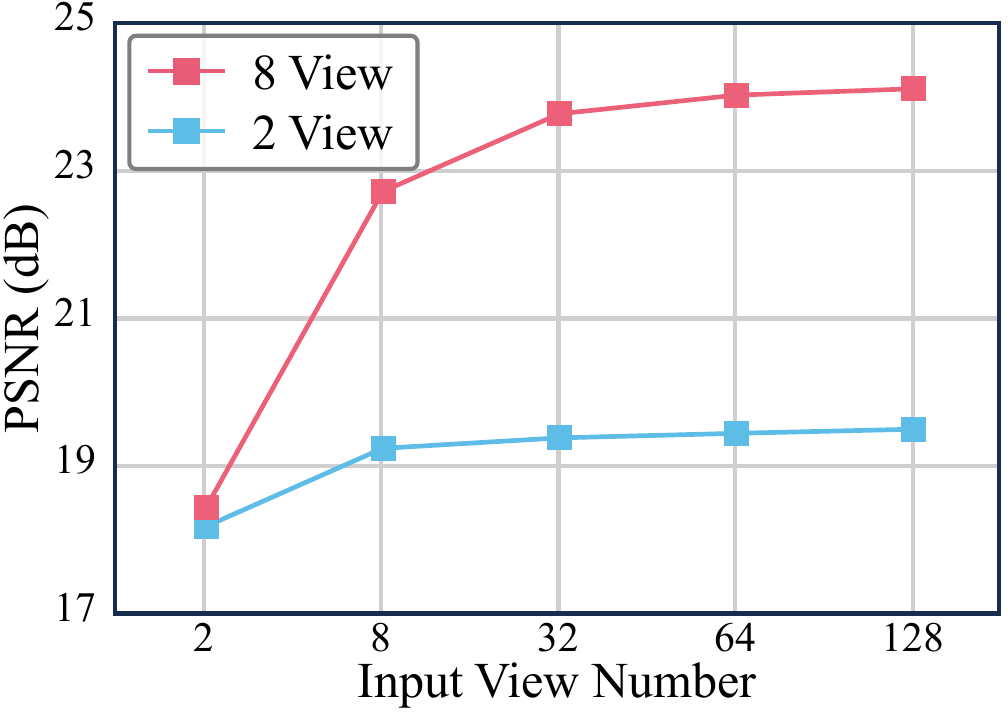}
\captionsetup{skip=3pt}
\caption{Training with 2 vs.\ 8 views.}
\label{fig:view_ablation}
\vspace{-2\baselineskip}
\end{wrapfigure}

\subsubsection{Ablation on the Number of Training Input Views}
\cref{fig:view_ablation} compares two renderers that differ only in the number of input views during training, 2 and 8, as the number of input views at test time grows from 2 to 128.
The renderer trained with 8 views yields higher PSNR at every input view count.
Writing more views into the fast weights during training teaches the renderer to compress many observations into $W$, whereas the renderer trained with 2 views saturates as more input views are given.
We therefore train our renderer with 8 input views to generalize better to a large number of input views.
\vspace{3ex}

\begin{table}[h]
\centering
\caption{Temporal consistency measured by flicker$\downarrow$~\citep{kim2026reonnvs}. ``--'' denotes settings a method does not support.}
\label{tab:flicker}
\footnotesize
\setlength{\tabcolsep}{5pt}
\resizebox{\linewidth}{!}{%
\begin{tabular}{lcccc}
\toprule
Method & DyCheck{\tiny\citep{dycheck}} & NVIDIA{\tiny\citep{nvidia_dynamic}} & Neural3D{\tiny\citep{li2022neural3dvideo}} & REON{\tiny\citep{kim2026reonnvs}} \\
\midrule
\rowcolor{gray!15}\multicolumn{5}{c}{\textbf{\textit{Optimization-based}}} \\
MoSca~\citep{lei2025mosca} & 37.93 & 43.82 & -- & -- \\
IGS~\citep{yan2025igs} & -- & -- & 27.29 & 58.00 \\
\midrule
\rowcolor{gray!15}\multicolumn{5}{c}{\textbf{\textit{Feedforward}}} \\
4DGT~\citep{xu20254dgt} & 34.55 & 65.37 & -- & -- \\
MoVieS~\citep{2026movies} & 24.50 & \cellcolor{second}41.05 & -- & -- \\
FSM~\citep{ma2026fsm} & \cellcolor{second}23.75 & 50.64 & \cellcolor{second}13.49 & 47.70 \\
REON~\citep{kim2026reonnvs} & -- & -- & 21.41 & \cellcolor{second}44.87 \\
Ours & \cellcolor{first}22.93 & \cellcolor{first}37.64 & \cellcolor{first}11.78 & \cellcolor{first}36.51 \\
\bottomrule
\end{tabular}%
}
\end{table}

\subsubsection{\rev{Temporal Consistency}}
\rev{Following REON~\citep{kim2026reonnvs}, we measure flicker, which compares the frame-to-frame changes of each rendered video with those of the ground-truth video from the same target camera, where lower is better.
As shown in \cref{tab:flicker}, \ours achieves the lowest flicker on every benchmark, since a single 4D point cloud guides the renderer across all target frames and keeps the rendered frames consistent over time.}

\begin{table}[h]
\centering
\caption{Sensitivity to the merge threshold, which controls the granularity of the clusters, and the selection threshold, which decides whether each cluster is dynamic.}
\label{tab:threshold}
\small
\setlength{\tabcolsep}{4pt}
\resizebox{\linewidth}{!}{%
\begin{tabular}{llccccccc}
\toprule
\multirow{2}{*}[-0.8ex]{Threshold} & \multirow{2}{*}[-0.8ex]{Value} & \multicolumn{4}{c}{DAVIS16-M{\tiny\citep{davis_16}}} & \multicolumn{3}{c}{NVIDIA{\tiny\citep{nvidia_dynamic}}} \\
\cmidrule(lr){3-6} \cmidrule(lr){7-9}
& & $\mathcal{J}$-Mean$\uparrow$ & $\mathcal{J}$-Recall$\uparrow$ & $\mathcal{F}$-Mean$\uparrow$ & $\mathcal{F}$-Recall$\uparrow$ & PSNR$\uparrow$ & SSIM$\uparrow$ & LPIPS$\downarrow$ \\
\midrule
\multirow{7}{*}{Merge} & 0.1 & 0.7086 & 0.7653 & 0.6862 & 0.7374 & 22.13 & 0.654 & 0.147 \\
& 0.2 & 0.7460 & 0.7907 & 0.7302 & 0.7763 & 22.17 & 0.658 & 0.146 \\
& 0.3 & 0.7985 & 0.8985 & 0.7762 & 0.8867 & 22.20 & 0.660 & 0.144 \\
& 0.4 (default) & 0.8139 & 0.9266 & 0.7876 & 0.9021 & 22.23 & 0.661 & 0.144 \\
& 0.5 & 0.7853 & 0.8954 & 0.7650 & 0.8826 & 22.17 & 0.656 & 0.145 \\
& 0.6 & 0.6769 & 0.7654 & 0.6410 & 0.6825 & 21.31 & 0.644 & 0.180 \\
& 0.7 & 0.1715 & 0.1789 & 0.1741 & 0.1379 & 19.82 & 0.624 & 0.227 \\
\midrule
\multirow{8}{*}{Selection} & 0.1 & 0.7542 & 0.8296 & 0.7528 & 0.8755 & 21.21 & 0.645 & 0.186 \\
& 0.2 & 0.7803 & 0.8632 & 0.7748 & 0.9031 & 21.70 & 0.652 & 0.164 \\
& 0.3 & 0.7963 & 0.8887 & 0.7846 & 0.9071 & 22.19 & 0.658 & 0.145 \\
& 0.4 & 0.8094 & 0.9118 & 0.7911 & 0.9096 & 22.22 & 0.661 & 0.144 \\
& 0.5 (default) & 0.8139 & 0.9266 & 0.7876 & 0.9021 & 22.23 & 0.661 & 0.144 \\
& 0.6 & 0.8102 & 0.9275 & 0.7812 & 0.8963 & 22.21 & 0.662 & 0.148 \\
& 0.7 & 0.7978 & 0.9211 & 0.7626 & 0.8765 & 22.19 & 0.658 & 0.143 \\
& 0.8 & 0.7759 & 0.9047 & 0.7323 & 0.8418 & 22.16 & 0.661 & 0.150 \\
\bottomrule
\end{tabular}%
}
\end{table}

\begin{table}[h]
\centering
\caption{Rendering quality on NVIDIA~\citep{nvidia_dynamic} with the dynamic masks of each segmentation method, keeping the geometry and the renderer fixed. We use the same NVIDIA scenes as \cref{tab:ablation_mask}.}
\label{tab:mask_swap}
\small
\setlength{\tabcolsep}{4pt}
\begin{tabular}{lcccc}
\toprule
Mask & PSNR$\uparrow$ & SSIM$\uparrow$ & LPIPS$\downarrow$ & Seg. Time (s)$\downarrow$ \\
\midrule
None (all static) & 19.89 & 0.626 & 0.237 & -- \\
SegAnyMo~\citep{huang2025seganymo} & 23.32 & 0.665 & 0.142 & 151.47 \\
VGGT4D~\citep{hu2026vggt4d} & 21.83 & 0.656 & 0.169 & 23.41 \\
GeoMotion~\citep{he2026geomotion} & \cellcolor{second}23.46 & \cellcolor{second}0.667 & \cellcolor{second}0.138 & \cellcolor{second}3.43 \\
Ours & \cellcolor{first}23.50 & \cellcolor{first}0.670 & \cellcolor{first}0.135 & \cellcolor{first}0.64 \\
\midrule
GT mask & 23.61 & 0.676 & 0.133 & -- \\
\bottomrule
\end{tabular}
\end{table}

\begin{table}[h]
\centering
\caption{Segmentation accuracy of \ours when each input depth map is multiplied by spatially smooth Gaussian noise with a standard deviation of $\sigma$\%.}
\label{tab:depth_perturb}
\small
\setlength{\tabcolsep}{4pt}
\begin{tabular}{lcccc}
\toprule
\multirow{2}{*}[-0.8ex]{Depth noise} & \multicolumn{4}{c}{DAVIS16-M{\tiny\citep{davis_16}}} \\
\cmidrule(lr){2-5}
& $\mathcal{J}$-Mean$\uparrow$ & $\mathcal{J}$-Recall$\uparrow$ & $\mathcal{F}$-Mean$\uparrow$ & $\mathcal{F}$-Recall$\uparrow$ \\
\midrule
None & 0.8139 & 0.9266 & 0.7876 & 0.9021 \\
2\% & 0.8138 & 0.9266 & 0.7873 & 0.9021 \\
5\% & 0.8135 & 0.9266 & 0.7865 & 0.9021 \\
10\% & 0.8127 & 0.9274 & 0.7846 & 0.9021 \\
\bottomrule
\end{tabular}
\end{table}

\begin{table}[h]
\centering
\caption{Rendering quality on NVIDIA~\citep{nvidia_dynamic} under depth and camera-pose perturbations of the input views. All perturbations are Gaussian with standard deviation $\sigma$. The target cameras are kept fixed, and depth perturbations are applied only to \ours.}
\label{tab:pose_perturb}
\small
\setlength{\tabcolsep}{4pt}
\resizebox{\linewidth}{!}{%
\begin{tabular}{ll*{12}{c}}
\toprule
\multirow{2}{*}[-0.8ex]{Perturbation} & \multirow{2}{*}[-0.8ex]{$\sigma$} & \multicolumn{3}{c}{Ours} & \multicolumn{3}{c}{FSM~\citep{ma2026fsm}} & \multicolumn{3}{c}{MoVieS~\citep{2026movies}} & \multicolumn{3}{c}{4DGT~\citep{xu20254dgt}} \\
\cmidrule(lr){3-5} \cmidrule(lr){6-8} \cmidrule(lr){9-11} \cmidrule(lr){12-14}
& & PSNR$\uparrow$ & SSIM$\uparrow$ & LPIPS$\downarrow$ & PSNR$\uparrow$ & SSIM$\uparrow$ & LPIPS$\downarrow$ & PSNR$\uparrow$ & SSIM$\uparrow$ & LPIPS$\downarrow$ & PSNR$\uparrow$ & SSIM$\uparrow$ & LPIPS$\downarrow$ \\
\midrule
None & -- & 22.23 & 0.661 & 0.144 & 20.54 & 0.544 & 0.314 & 18.11 & 0.536 & 0.269 & 14.67 & 0.319 & 0.640 \\
\midrule
Depth & 2\% & 21.95 & 0.636 & 0.155 & -- & -- & -- & -- & -- & -- & -- & -- & -- \\
 & 5\% & 21.37 & 0.581 & 0.188 & -- & -- & -- & -- & -- & -- & -- & -- & -- \\
 & 10\% & 20.52 & 0.520 & 0.248 & -- & -- & -- & -- & -- & -- & -- & -- & -- \\
\midrule
Rotation & 0.5$^\circ$ & 19.91 & 0.458 & 0.220 & 19.44 & 0.440 & 0.350 & 17.23 & 0.391 & 0.294 & 14.62 & 0.318 & 0.648 \\
 & 1$^\circ$ & 18.84 & 0.401 & 0.289 & 18.69 & 0.392 & 0.392 & 16.58 & 0.344 & 0.339 & 14.64 & 0.314 & 0.648 \\
 & 2$^\circ$ & 17.71 & 0.348 & 0.402 & 17.60 & 0.365 & 0.407 & 15.80 & 0.305 & 0.419 & 14.60 & 0.311 & 0.650 \\
\midrule
Translation & 0.5\% & 19.35 & 0.434 & 0.225 & 18.85 & 0.407 & 0.363 & 16.98 & 0.354 & 0.300 & 14.69 & 0.319 & 0.642 \\
 & 1\% & 18.21 & 0.374 & 0.297 & 17.60 & 0.349 & 0.428 & 16.35 & 0.314 & 0.346 & 14.68 & 0.317 & 0.639 \\
 & 2\% & 17.15 & 0.344 & 0.406 & 16.26 & 0.311 & 0.517 & 15.53 & 0.278 & 0.437 & 14.69 & 0.316 & 0.637 \\
\bottomrule
\end{tabular}%
}
\end{table}

\begin{table}[h]
\centering
\caption{Training input of the refinement U-Net.}
\label{tab:refine_input}
\small
\setlength{\tabcolsep}{4pt}
\resizebox{\linewidth}{!}{%
\begin{tabular}{lcccccccc}
\toprule
\multirow{2}{*}[-0.8ex]{Refinement training input} & \multicolumn{4}{c}{DAVIS16-M{\tiny\citep{davis_16}}} & \multicolumn{4}{c}{DAVIS17-M{\tiny\citep{davis_17}}} \\
\cmidrule(lr){2-5} \cmidrule(lr){6-9}
& $\mathcal{J}$-Mean$\uparrow$ & $\mathcal{J}$-Recall$\uparrow$ & $\mathcal{F}$-Mean$\uparrow$ & $\mathcal{F}$-Recall$\uparrow$ & $\mathcal{J}$-Mean$\uparrow$ & $\mathcal{J}$-Recall$\uparrow$ & $\mathcal{F}$-Mean$\uparrow$ & $\mathcal{F}$-Recall$\uparrow$ \\
\midrule
Predicted coarse mask & 0.8001 & 0.9161 & 0.7672 & 0.8881 & 0.8225 & 0.9289 & 0.7931 & 0.9008 \\
GT-derived coarse mask (Ours) & \cellcolor{first}0.8139 & \cellcolor{first}0.9266 & \cellcolor{first}0.7876 & \cellcolor{first}0.9021 & \cellcolor{first}0.8342 & \cellcolor{first}0.9353 & \cellcolor{first}0.8068 & \cellcolor{first}0.9099 \\
\bottomrule
\end{tabular}%
}
\end{table}

\subsubsection{\rev{Robustness of the Complete Pipeline}}
\rev{We examine how errors from intermediate stages affect the final rendering.
\cref{tab:threshold} varies the merge threshold, which controls the granularity of the clusters, and the selection threshold, which decides whether each cluster is dynamic.
Rendering quality on NVIDIA~\citep{nvidia_dynamic} stays within 0.1\,dB PSNR of the default for merge thresholds from 0.1 to 0.5 and selection thresholds from 0.3 to 0.8, while $\mathcal{J}$-Mean varies from 0.71 to 0.81 over these ranges.
\cref{tab:mask_swap} replaces only our dynamic masks with those of each method in \cref{tab:masking}, keeping the geometry and the renderer fixed.
Rendering quality follows the segmentation accuracy, and our masks yield the rendering quality closest to that of the ground-truth masks with the shortest segmentation time.
When a mask misses part of a moving object, the missed points are accumulated into the static point cloud and appear as ghosting in the projection, and the renderer suppresses these artifacts using appearance from the input views.
\cref{tab:depth_perturb} and \cref{tab:pose_perturb} report segmentation and rendering quality when the depth and camera poses of the input views are perturbed, keeping the target cameras fixed.
Segmentation accuracy remains almost unchanged under depth perturbations, since segmentation does not use camera poses and depth enters only the refinement U-Net.
Rendering quality is less sensitive to depth errors than to camera-pose errors, as the largest depth perturbation of 10\% lowers the PSNR of \ours by 1.71\,dB, less than the smallest rotation and translation perturbations of 0.5$^\circ$ and 0.5\%, which lower it by 2.32\,dB and 2.88\,dB.
Depth errors mainly affect the point cloud, which the renderer corrects using appearance from the input views, while camera-pose errors also distort the scene memory of the renderer, which is built from the Pl\"ucker ray maps of the input poses.
Under the same pose perturbations, \ours achieves the highest PSNR and the lowest LPIPS among all feedforward methods at every level.
Finally, \cref{tab:refine_input} shows that training the refinement U-Net on ground-truth-derived coarse masks yields higher accuracy than training on predicted coarse masks, since ground-truth-derived masks contain mostly the boundary errors that the refinement U-Net is designed to correct.}

\begin{table}[!ht]
\centering
\caption{LaCAT ablation.}
\label{tab:lacat_full}
\small
\setlength{\tabcolsep}{4pt}
\resizebox{\linewidth}{!}{%
\begin{tabular}{l*{15}{c}}
\toprule
\multirow{2}{*}[-0.8ex]{Method} & \multicolumn{3}{c}{RE10K{\tiny\citep{re10k}}} & \multicolumn{3}{c}{NVIDIA{\tiny\citep{nvidia_dynamic}}} & \multicolumn{3}{c}{DyCheck{\tiny\citep{dycheck}}} & \multicolumn{3}{c}{Neural3D{\tiny\citep{li2022neural3dvideo}}} & \multicolumn{3}{c}{REON{\tiny\citep{kim2026reonnvs}}} \\
\cmidrule(lr){2-4} \cmidrule(lr){5-7} \cmidrule(lr){8-10} \cmidrule(lr){11-13} \cmidrule(lr){14-16}
& PSNR$\uparrow$ & SSIM$\uparrow$ & LPIPS$\downarrow$ & PSNR$\uparrow$ & SSIM$\uparrow$ & LPIPS$\downarrow$ & mPSNR$\uparrow$ & mSSIM$\uparrow$ & mLPIPS$\downarrow$ & PSNR$\uparrow$ & SSIM$\uparrow$ & LPIPS$\downarrow$ & PSNR$\uparrow$ & SSIM$\uparrow$ & LPIPS$\downarrow$ \\
\midrule
LaCT~\citep{zhang2026lact} & 22.31 & 0.650 & 0.261 & 21.27 & 0.449 & 0.467 & 16.69 & 0.420 & 0.224 & 20.31 & 0.661 & 0.373 & 22.84 & 0.574 & 0.289 \\
CrossAttn + LaCT & 22.38 & 0.678 & 0.245 & 21.31 & 0.451 & 0.472 & 16.73 & 0.421 & 0.222 & 20.42 & 0.658 & 0.375 & 23.09 & 0.587 & 0.266 \\
LaCAT (intra) & \cellcolor{second}23.79 & \cellcolor{second}0.724 & \cellcolor{second}0.193 & \cellcolor{second}21.79 & \cellcolor{first}0.486 & \cellcolor{second}0.446 & \cellcolor{second}17.22 & \cellcolor{second}0.423 & \cellcolor{second}0.218 & \cellcolor{second}20.88 & \cellcolor{second}0.664 & \cellcolor{second}0.368 & \cellcolor{second}23.32 & \cellcolor{second}0.606 & \cellcolor{second}0.245 \\
LaCAT (full) & \cellcolor{first}24.12 & \cellcolor{first}0.734 & \cellcolor{first}0.180 & \cellcolor{first}21.86 & \cellcolor{first}0.486 & \cellcolor{first}0.440 & \cellcolor{first}17.36 & \cellcolor{first}0.425 & \cellcolor{first}0.213 & \cellcolor{first}21.14 & \cellcolor{first}0.665 & \cellcolor{first}0.366 & \cellcolor{first}23.95 & \cellcolor{first}0.645 & \cellcolor{first}0.217 \\
\bottomrule
\end{tabular}%
}
\end{table}

\subsubsection{\rev{LaCAT Ablation on All Benchmarks}}
\rev{\cref{tab:lacat_full} extends the comparison in \cref{tab:ablation_lacat} to DyCheck~\citep{dycheck}, Neural3D~\citep{li2022neural3dvideo}, and REON~\citep{kim2026reonnvs}.
LaCAT (full) achieves the best results on all five benchmarks, and even LaCAT (intra) outperforms CrossAttn + LaCT on all of them.
The gain of LaCAT (full) over LaCAT (intra) grows with the number of input frames, since more frames provide more cross-view relationships to exploit.
It increases from 0.07\,dB on NVIDIA with 12 frames to 0.14\,dB on DyCheck with 32 frames, and to 0.26, 0.33, and 0.63\,dB on Neural3D, RealEstate10K, and REON with 128 frames.}

\subsection{Discussion on LaCAT}
Test-time training methods update fast weights $W$ so that $f_W$ maps an input to a target, then read them out with a query. Prior work has almost exclusively varied how this memory is written, through the update rule~\citep{schlag2021linear,yang2024deltanet,behrouz2025titans,zhang2026lact,ma2026fsm} or the loss~\citep{behrouz2025miras,behrouz2025atlas,vonoswald2025mesanet}, while keeping the premise that a token's key is fitted to its own value. The few that change what is written~\citep{feng2026inplace,ouyang2026tttntp} build the target from neighboring tokens at preset offsets and use it in place of the value. LaCAT also changes what is written, but differs in two respects. Contributing tokens are chosen by content through attention rather than by position, and the original value is retained rather than replaced. The update rule and loss of LaCT are left untouched. Unlike prior work, LaCAT therefore lets the memory store a target assembled from the whole input while preserving the original association.

Prior hybrids of attention and test-time training place attention either before the fast-weight layer so that keys and values are contextualized before being written~\citep{zhang2026lact}, or after it so that the attention output is summed with the memory readout~\citep{munkhdalai2024infini,zhang2026lact}. 
In contrast, LaCAT runs attention among the input tokens and places its output inside the target, so the memory still learns to associate each query with that target through the same gradient step as LaCT. 
Output-side mixing recomputes attention per query, whereas target-side mixing runs it once per scene and leaves the apply operation identical to LaCT. Attention thus enters the write operation itself rather than surrounding it.

\subsection{Limitations}
\label{sec:app_limitations}
Our method belongs to deterministic feedforward NVS~\citep{charatan2024pixelsplat,chen2024mvsplat,xu2024depthsplat,jin2025lvsm,jiang2025rayzer,xu20254dgt,2026movies,ma2026fsm,kim2026reonnvs}, which predicts each target view from the input observations in a single forward pass.
The output is therefore determined entirely by what the input views contain, and regions unseen from the input views come out blurry because the renderer has no information to reconstruct them.
Generative approaches~\citep{yu2025viewcrafter,wu2025cat4d,ren2025gen3c,yu2025trajectorycrafter,bai2025recammaster,lin2026vista4d} instead fill such regions with plausible details through multi-step sampling, at a rendering cost far above real time.
Our method also depends on the accuracy of the geometric foundation model.
While the implicit renderer can compensate for moderate errors, large depth or pose errors corrupt the conditioning map and degrade rendering quality.
In addition, dynamic points exist only at the input timesteps, so our method renders novel views at observed timesteps and does not synthesize novel timesteps.
Finally, the attention in the LaCAT update spans all input views, so the update requires the entire input at once and its cost grows with the number of input views, although it runs only once per scene.
A promising future direction is to incorporate generative priors while preserving real-time rendering, to reconstruct complete scenes with plausible details in unseen regions.

\end{document}